\documentclass[10pt,twocolumn,letterpaper]{article}

\usepackage[pagenumbers]{cvpr} % To force page numbers, e.g. for an arXiv version

\definecolor{cvprblue}{rgb}{0.21,0.49,0.74}
\usepackage[pagebackref,breaklinks,colorlinks,allcolors=cvprblue]{hyperref}
\usepackage{url}
\usepackage[utf8]{inputenc}
\usepackage[T1]{fontenc}
\usepackage{booktabs}
\usepackage{amsfonts}
\usepackage{amsmath}
\usepackage{float}
\usepackage{placeins}
\usepackage{amssymb}
\usepackage{nicefrac}
\usepackage{microtype}
\usepackage{xcolor}
\usepackage{graphicx}
\usepackage{subcaption}
\usepackage{multirow}
\usepackage[table]{xcolor}
\usepackage[normalem]{ulem}
\usepackage{cancel}
\usepackage{dsfont}
\usepackage{stfloats} 
\usepackage[nohyperlinks]{acronym}

\usepackage[numbers,sort&compress]{natbib}

\newcommand{\parahead}[1]{%
  \medskip\noindent\textbf{#1}}

\def\confName{CVPR}
\def\confYear{2027}

\acrodef{FM}{foundation model}
\acrodef{VLFM}{vision--language foundation model}
\acrodef{WSI}{whole-slide image}
\acrodef{OS}{overall survival}
\acrodef{C-index}{concordance index}
\acrodef{CDF}{cumulative distribution function}
\acrodef{DOCL}{discrete outcome contrastive learning}
\acrodef{TRACE}{Time-aware Representation Alignment via Contrastive Encoding}
\acrodef{CLIP}{contrastive language--image pretraining}
\acrodef{CPath}{computational pathology} 
\acrodef{MLP}{Multilayer Perceptron}
\acrodef{MIL}{multiple instance learning}

\title{Outcome-Guided Contrastive Learning for Survival Prediction from Histopathology Images}

\author{
Akanimoh Adeleye$^{1,2}$ \quad
Richard R. Chen$^{1}$ \quad
Sina Ghandian$^{1}$ \\
Sabri Mustafa Kahya$^{1}$ \quad
Jana Lipkova$^{1,2*}$ \\[4pt]
$^{1}$University of California, Irvine, USA \quad
$^{2}$Chao Family Comprehensive Cancer Center, Irvine, USA \\
{\tt\small \{aadeleye, jlipkova\}@uci.edu}
}
\begin{document}
\raggedbottom

\maketitle
{\let\thefootnote\relax\footnotetext{%
$^{*}$Corresponding author.}}
\begin{abstract}
Pathology foundation models (FMs) have substantially improved the performance of diagnostic AI models; however the gains in prognostic predictions have been more limited. We hypothesize that the reason for this performance gap is that FMs learn representations that discriminate well between distinct disease subtypes, but are not sensitive to different outcomes among patients with the same diagnosis. To address this, we introduce TRACE, a lightweight adapter built on top of frozen vision-language pathology FMs that learns prognostically relevant representations through outcome-guided contrastive learning. Unlike standard vision-language pathology FMs, which align diagnostic images with text describing the current image, TRACE aligns the diagnostic images with text describing patients’ future outcomes. We further introduce inductive bias, postulating that patients with similar survival times should occupy similar regions in the feature space. We show that TRACE embeddings exhibit stronger organization with respect to patient outcomes, which in turn enables training of more accurate downstream survival models. We validate TRACE across five cancer types and multiple external cohorts, demonstrating that TRACE not only improves performance and calibration of survival models, but also reduces center-specific bias and improves generalization to external cohorts. Together, these results show that outcome-guided contrastive learning can transform rich representations learned by general FMs into features relevant for survival predictions in oncology. Our code is available at \href{https://github.com/OctopathLab/TRACE}{https://github.com/OctopathLab/TRACE}

\end{abstract}    
%~~~~~~~~~~~~~~~~~~~~~~~~~~~~~~~~~~~~~~~~~~~~~~~~~~~~~~
\begin{figure*}[t]
    \centering
    \vspace{-3mm}
    \includegraphics[width=0.95\linewidth]{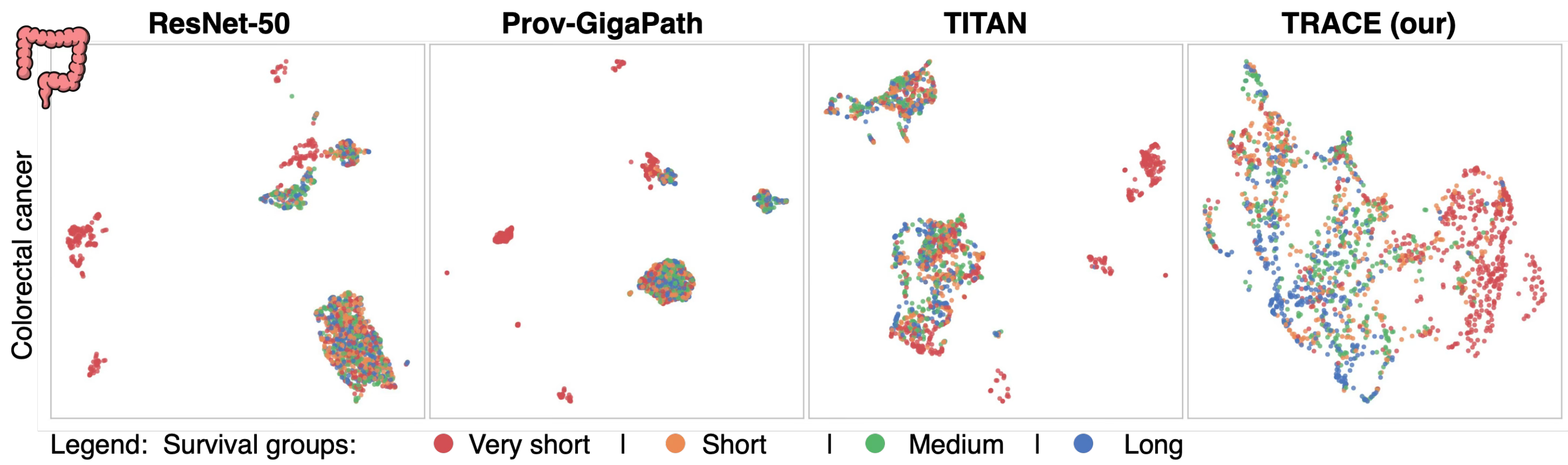}
    \vspace{-2mm}
    \caption{
    \textbf{Outcome-Guided Representation Learning.} UMAP visualization of slide embeddings from ResNet-50, Prov-GigaPath, TITAN, and TRACE for patients with colorectal cancer, colored by survival group. While existing FMs primarily learn features that distinguish diagnostic categories, TRACE learns representations that better capture prognostic differences among patients with the same diagnosis.  
    }
    \label{fig:umap_resnet_giga_titan_trace}
\end{figure*}

%------------------

%=======================================
%  SECTION: INTRODUCTION
%=======================================
\section{Introduction} \label{sec:intro}
%---------------------------------------
\Acp{FM} have transformed \ac{CPath} over the past five years \cite{wang2022transformer,neidlinger2025benchmarking,campanella2025clinical,lipkova2024age}. Pretrained on large-scale histopathology datasets with self-supervised or vision-language learning objectives \cite{caron2021emerging,oquab2023dinov2,he2022masked,radford2021learning,yu2022coca}, these models learn rich morphological representations that can be used as general-purpose feature encoders for a wide range of downstream  models. Several studies and benchmarks have demonstrated that FMs improve accuracy and robustness of downstream models while requiring less task-specific training data than models with encoders pretrained on natural images \cite{campanella2025clinical,neidlinger2025benchmarking,ma2025pathbench,lipkova2024age}. \acp{FM} were also shown to reduce demographic bias in the downstream predictions~\cite{vaidya2024demographic}. As a result, FMs have become the standard feature extraction backbone in \ac{CPath}.
\vspace{2mm}
%------------------------------------------

%------------------------------------------
The ability of \acp{FM} to train more accurate downstream models with less labeled data is particularly valuable for prognostic predictions, such as survival or treatment response, where assembling large cohorts is challenging due long-term follow-ups and the prevalence of censored cases, which further reduce the effective sample size. However, the benefits of FMs do not extend equally to prognostic tasks. Benchmarks ~\cite{campanella2025clinical,ma2025pathbench} show that FMs outperform baseline ResNet-50~\cite{he2016deep} pretrained on ImageNet~\cite{deng2009imagenet} by 7--17\% on disease subtyping and mutation prediction, but only by 1-4\% on prognostic tasks, where some FMs are even outperformed by ResNet-50.  \Acp{VLFM}~\cite{lu2024conch,ding2025multimodal,wang2024pathology,huang2023visual,xiang2025vision}, which align histology images with captions or pathology reports through \ac{CLIP}~\cite{radford2021learning}, could in principle improve prognostic prediction by injecting additional clinical context beyond morphology. Yet while current \acp{VLFM} match or exceed vision-only FMs on classification tasks~\cite{neidlinger2025benchmarking}, they offer no substantial advantage for prognostic predictions in pathology benchmarks \cite{campanella2025clinical,ma2025pathbench}. These observations suggest that current FMs learn representations that differentiate well between distinct disease subtypes, but are less sensitive  to differences in clinical outcome among patients with the same diagnosis (as shown in \cref{fig:umap_resnet_giga_titan_trace}).
\vspace{2mm}
%------------------------------------------

%------------------------------------------
To address this, we introduce \Ac{TRACE}, a lightweight adapter built on top of a pretrained VLFMs optimized to learn features of prognostic relevance. Unlike conventional VLFMs \cite{lu2024conch,ding2025multimodal,wang2024pathology,huang2023visual,xiang2025vision} that align histopathology images with text descriptions of their morphological and diagnostic characteristics, TRACE aligns the images with descriptions of patients' clinical outcomes to guide representation learning toward prognostic features. The standard CLIP framework, however, uses an instance-level contrastive objective that aligns each image with its corresponding text while treating all other image–text pairs as negatives. This approach can create conflicting supervision when learning prognostic representations because patients with similar survival times (\textit{e.g.} 6 vs 7 months) are pushed apart as strongly as patients with very different outcomes (\textit{e.g.} 6 vs.\ 30 months). Moreover, clinical outcomes are frequently right-censored, meaning that the exact event time is unknown for patients who remain event-free at their last follow-up, and thus their similarity to other patients is only partially defined. To address these challenges, we introduce an \textit{outcome-guided contrastive objective} that incorporates the inductive bias that patients with similar clinical outcomes should occupy nearby regions in the embedding space. We further develop \textit{censoring-aware strategy} to incorporate right-censored observations into TRACE representation learning. 
\vspace{2mm}
%------------------------------------------

%------------------------------------------
We show that TRACE learns embeddings that are more closely associated with patient outcomes, which in turn allows training of more accurate downstream survival models. We validate TRACE across five cancer types and eight external cohorts, demonstrating improvements in both model performance and calibration. We further show that by aligning features according to outcome rather than semantic similarity, TRACE reduces site-specific signatures, which arise from differences in staining and scanning protocols across centers and can bias AI models~\cite{howard2021impact,komen2024batch,dejong2025unrobust,tizhoosh2026rethinking}. 
\\
% -----

In summary, our contributions are: (1) a novel framework that aligns histopathology images with textual descriptions of patient outcomes rather than diagnostic content to learn prognostically relevant representations; (2) an outcome-guided contrastive objective that captures similarities between patient outcomes while incorporating right-censored observations; (3) extensive validation across five cancer types and eight external cohorts; and (4) evidence that learning representations based on prognostic similarities reduces site-specific bias.
%================================================

%=======================================
% SECTION: RELATED WORKS
%=======================================
\section{Related Work}

%--------------------------------------
\subsection{CPath and Foundation Models.}
\textbf{Computational pathology} develops algorithms that analyze digitized \acp{WSI} to support diagnosis, prognosis, and treatment selection~\cite{song2023ai}. WSIs are gigapixel images that are often too large to fit in memory. In practice, a WSI is therefore partitioned into patches, which are encoded by a feature extractor and aggregated into a
slide-level representation for downstream prediction using \acp{MIL}~\cite{ilse2018abmil,lu2021clam} or other strategies \cite{song2023ai,lipkova2022artificial}.
%------------------------

%------------------------
\parahead{Pathology foundation models} are general-purpose encoders pretrained on large collections of histology images to
learn rich representations of tissue morphology and signatures. FMs enable the training of more accurate and robust downstream models than encoders pretrained on natural images \cite{lipkova2024age,vaidya2024demographic,song2023ai}. Over the past five years, a large number of pathology FMs have been developed; we refer the reader to recent reviews~\cite{song2023ai,xiong2025survey,bilal2025foundation,lipkova2024age} and benchmarks~\cite{ma2025pathbench,ma2025generalizable,campanella2025clinical,neidlinger2025benchmarking} for a comprehensive summary and provide high-level overview here. Pathology FM can be grouped by feature level and modality: (1)~\emph{Patch-level FMs} learn embeddings of small image patches
(\eg, $256\times256$ pixels), typically using self-distillation and masked image modeling objectives in a student--teacher
framework~\cite{oquab2023dinov2,zhou2022ibot}, as in UNI and
Virchow~\cite{chen2024uni,vorontsov2024foundation} FMs. The resulting patch-level embeddings are then typically use with MIL methods to train the downstream task predictions. 
%------------------
(2)~\emph{Slide-level FMs} instead include the aggregation step inside the pretraining and produce a single embedding per WSIs. Examples of slide-level FMs include Prov-GigaPath, TITAN, or Prism~\cite{xu2024whole,ding2025multimodal,shaikovski2024prism}. Since these embeddings provide representation from the whole slide, they might be more suitable for prognostic predictions where larger context matters \cite{song2023ai,xu2024whole}. Thanks to their light compact form, these embeddings are often used with simple predictions heads such as linear models or \acp{MLP}.
%------------------
(3)~\emph{Multimodal FMs} align histology with a
second modality, most commonly text such as image captions or pathology
reports~\cite{huang2023visual,lu2024conch,ding2025multimodal,
shaikovski2024prism,xiang2025vision} while other modalities like genomics or transcriptomics are also used ~\cite{jaume2024tangle,xu2025mstar}. The paired modality is used to provide additional information to learn better image representation. The resulting FMs are then used as image encoders for the downstream tasks. Multimodal FMs  often outperform image-only FMs on classification tasks~\cite{neidlinger2025benchmarking}, but show no consistent advantage on prognostic tasks~\cite{ma2025pathbench}.  Even when the paired modality carries
prognostic information, as transcriptomic profiles often do,
alignment objectives treat it as a description of the tissue, so its prognostic value is not explicitly exploited.
To our knowledge, no prior \acp{VLFM} aligns images with descriptions of patients'
future clinical outcomes. A notable related work is
MOOZY~\cite{kotp2026moozy}, a vision-only FM that
includes supervised survival prediction among its pretraining tasks. %, whereas TRACE learns outcome structure through image--text alignment.
%--------------------------------------

%--------------------------------------
\subsection{Contrastive Learning.}
Contrastive learning is a framework for learning an embedding space in which positive pairs (similar samples) are pulled together and negative pairs (dissimilar samples) are pushed apart~\cite{oord2018representation,chen2020simple}. We first review general contrastive methods, not specific to pathology or survival analysis, and then discuss their use in computational pathology.
%----------------

%----------------
\parahead{Contrastive targets.} We organize existing methods by the structure of their targets, \ie, how positive pairs are defined, and distinguish five types:\\
%----------------
\emph{(1) Binary, instance-level targets.} In self-supervised learning, the only positive is another view of the same
sample~\cite{sohn2016improved,oord2018representation,chen2020simple}. For instance an image and an augmented version of the image form a positive pair, while all other images in the batch serve as negatives. CLIP~\cite{radford2021learning} applies the same idea across modalities, treating each image and its paired text, such as a caption, as the only positive pair.\\
%----------------
\emph{(2) Binary, label-defined targets.} Supervised contrastive learning, such as SupCon~\cite{khosla2020supervised} and UniCL~\cite{yang2022unified}, uses class labels to define positives: all samples of the same class are positives for one another, \eg, all images of dogs, while images of other classes, such as cats, serve as negatives.\\
%----------------
\emph{(3) Soft, semantic targets.} Soft-target variants of CLIP relax the
one-hot target using intra-modal or label
similarity~\cite{gao2024softclip,srinivasa2023cwcl,sobal2025xsample}: an
image of a boat and the caption ``a ship at sea'' are not a matched pair,
but receive a partial positive weight because they are semantically
similar. \\ %The targets are graded, but the similarities are semantic rather than tied to an ordered outcome.
%----------------
\emph{(4) Soft, continuous targets.} To incorporate continuous labels, the $y$-Aware InfoNCE loss~\cite{dufumier2021contrastive} weights positive pairs by metadata similarity, \eg, so that patients aged 60 and 62 are weighted more strongly than patients aged 60 and 80, while
$\mathcal{L^{\text{exp}}}$~\cite{barbano2023contrastive,barbano2025robust}
extends this idea to regression by using label similarity to weight positive alignment and modulate repulsion. Rank-N-Contrast~\cite{zha2023rank} instead constrains the embedding space to preserve the ordering of label distances. These methods capture ordered labels but do not account for the partial ordering introduced by censoring.\\
%----------------
\emph{(5) Censored survival targets.} Under right censoring, the ordering
between patients is only partially known: a patient censored at 10 months is known to outlive a patient with an event at 6 months, but not one with an event at 12 months. Survival-specific contrastive methods adapt the
models to such settings, constructing negatives of adjustable hardness from survival durations~\cite{nayebikerdabadi2023contrastive}, applying rank-based contrast~\cite{saeed2024survrnc}, or down-weighting negatives with similar event times~\cite{lee2024toward}.
%----------------

%----------------
\parahead{Contrastive learning in CPath.}
Beyond self-supervised pretraining, contrastive learning in computational pathology is used mainly to align histology with other modalities, including
text~\cite{huang2023visual,lu2024conch,ding2025multimodal}, molecular
profiles~\cite{jaume2024tangle,xu2025mstar,yang2025hysurvpred}, and other images such as
immunohistochemistry~\cite{jaume2024multistain}, following the instance-level formulation of CLIP. Recent works have begun to incorporate prognostic signal during representation learning: H2-Surv~\cite{yang2026h2} applies rank-based contrast between histopathology and genomic features in hyperbolic space, while VLSA~\cite{liu2025vlsa} use descriptions of prognostically relevant histological findings, such as tumor border appearance, mitotic activity, or necrosis, to guide the model toward these features. In all cases, however, the text describes the tissue at the time of diagnosis rather than the patient's subsequent clinical course. TRACE instead aligns histology with patient-specific descriptions of future outcomes, and combines several of the ideas above within a single cross-modal objective: soft targets that relax instance-level positives (categories 2--3), weights derived from the ordering of a continuous outcome (category 4), and censoring-aware handling of partially known outcomes (category 5). To our knowledge, TRACE is the first method to bring outcome-ordered, censoring-aware targets into image--text alignment.

\begin{figure*}[t]
    \centering
    \includegraphics[width=0.95\linewidth]{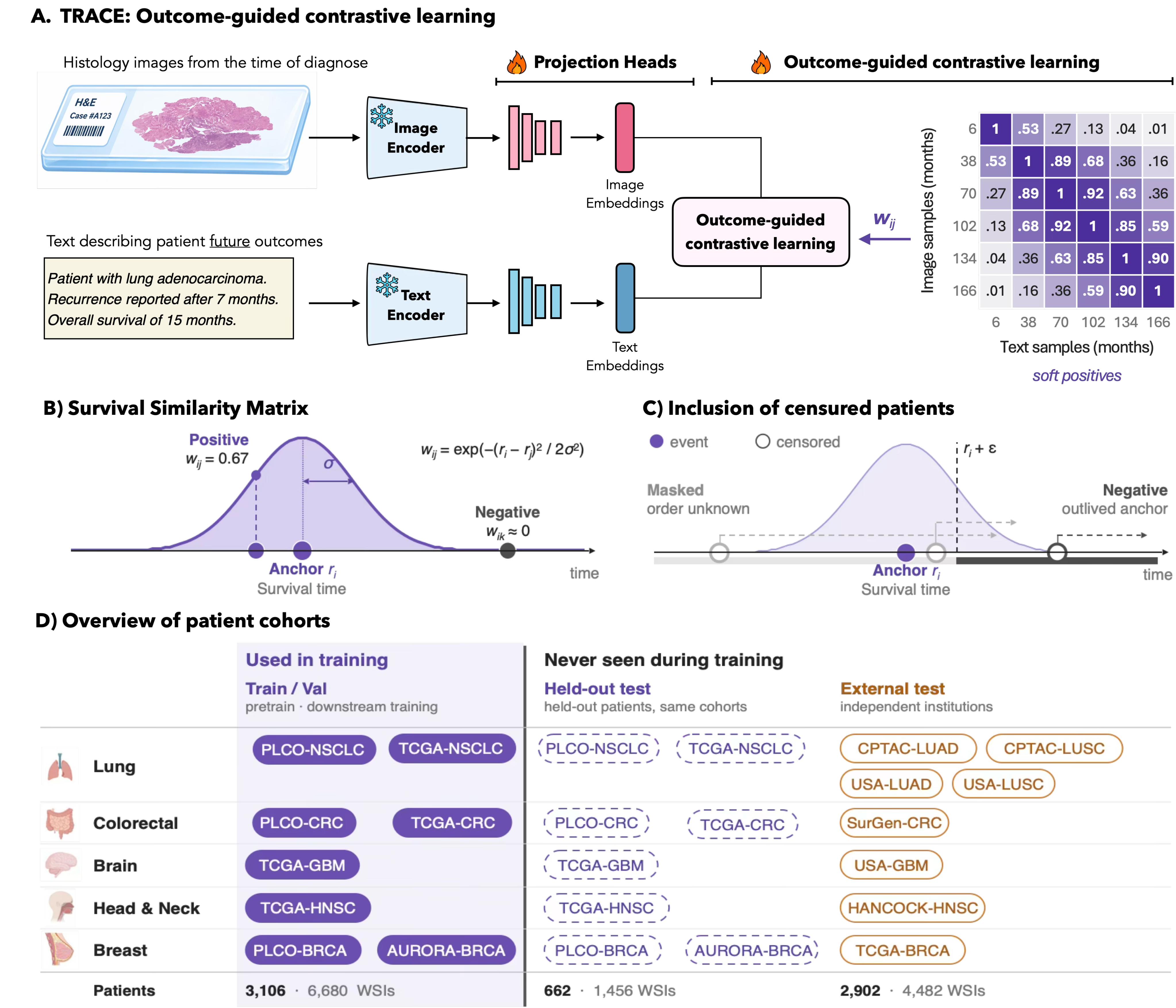}
\caption{\textbf{Overview of TRACE.} \textbf{(A)} Histology images from the
time of diagnosis and text describing patients' future outcomes are embedded
by the frozen image and text encoders of a pretrained \ac{VLFM}.
Modality-specific projection heads are trained with an outcome-guided contrastive
objective, in which the survival similarity matrix $W$ assigns soft positive
weights to image--text pairs of patients with similar outcomes.
\textbf{(B)} $W_{ij}$ is a Gaussian kernel over normalized survival ranks: patients with nearby ranks act as soft positives, distant patients receive near-zero weight, and the bandwidth $\sigma$ sets the width of the neighborhood. \textbf{(C)} Censored patients are included as negatives only
if their follow-up exceeds the anchor's event rank by a margin
$\varepsilon$; pairs whose survival ordering is unknown are masked.
\textbf{(D)} Patient cohorts. For each cancer type, TRACE and the downstream survival models are trained on the training and validation splits and evaluated on held-out patients from the same cohorts and on external
cohorts from independent institutions.}
\label{fig:method}
    \label{fig:overview}
\end{figure*}
%~~~~~~~~~~~~~~~~~~~~~~~~~~~~~~~~~~~~~~~~~~~~~~~~~~~~~~

\vspace{-1mm}
%=======================================
%  SECTION: Method
%=======================================
\section{Method} \label{sec:method}
%---------------------------------------------
We introduce TRACE, a lightweight adapter built on top of a pretrained \acp{VLFM} optimized to learn features of prognostic relevance (\cref{fig:overview}). TRACE consists of two components: (1)~modality-specific projection heads (\cref{subsec:meth_proj_heads}) and (2)~outcome-guided contrastive objective that encourages patients with similar
outcomes to occupy nearby regions in the embedding space (\cref{subsec:meth_OGCL}).
We further extend the objective to include patients with right-censored data (\cref{subsec:meth_censured}). TRACE is then used as a frozen
encoder for downstream survival prediction across multiple cancer types (\cref{sec:experiments}).
\vspace{-1mm}
%------------------------------------------

%------------------------------------------
\parahead{Problem formulation:} Let $\mathcal D=\{(x_i,y_i,t_i,\delta_i)\}_{i=1}^{N}$ denote a training cohort of $N$ patients, where $x_i$ represents the \ac{WSI} of patient $i$, $y_i$ denotes a text description of the patient's clinical course (\textit{e.g.}, \texttt{“Patient with stage II lung adenocarcinoma, with recurrence after 7 months and overall survival 14 months”}; see Suppl. Materials for the text templates), and $t_i$ is the observed survival or last follow-up time. The event indicator $\delta_i\in\{0,1\}$ distinguishes patients with observed events $(\delta_i=1)$ from right-censored observations $(\delta_i=0)$. The text is used only during representation learning; at inference TRACE is used as a frozen image encoder.
%------------------------------------------

%------------------------------------------
\subsection{Modality Specific Projection Heads}\label{subsec:meth_proj_heads}
TRACE builds on TITAN~\cite{ding2025multimodal}, a \ac{VLFM} that produces slide-level embeddings, but can be applied to other slide-level \ac{VLFM}, such as PRISM \cite{shaikovski2024prism}. Working at the slide level allows direct alignment with patient-level outcomes, without the need to identify prognostically relevant patches or train a patch aggregation model. For patient $i$ we compute image and text embeddings using TITAN's frozen image and text encoders, $f$ and $g$, as
% %----------------
$\mathbf{z}_i^{I} = f(x_i) \in \mathbb{R}^{768}$ and
$\mathbf{z}_i^{T} = g(y_i) \in \mathbb{R}^{768}$.
% %----------------
To adapt these representations to prognostic features, we introduce two modality-specific projection heads, $h_{\phi_I}$ and $h_{\phi_T}$,  with learnable parameters $\phi_I$ and $\phi_T$.  Both heads consist of the same 4-layer MLP architecture with layer normalization, ReLU activation,  and dropout (see Suppl. Materials for details and ablation of alternative architectures). The L2-normalized TRACE image and text embeddings, $\mathbf{v}_i$, $\mathbf{u}_i \in \mathbb{R}^{640}$, are defined as:
%----------------
\begin{equation*}
% \begin{aligned}
\mathbf{v}_i = \frac{h_{\phi_I}(\mathbf{z}_i^I)}
{\|h_{\phi_I}(\mathbf{z}_i^I)\|_2}  \, \text{,} \, \mathbf{u}_i = \frac{h_{\phi_T}(\mathbf{z}_i^T)}
{\|h_{\phi_T}(\mathbf{z}_i^T)\|_2} .
% \end{aligned}
\end{equation*}
%----------------
The projection heads are trained using the outcome-guided contrastive objective, while the TITAN encoder remains frozen. This preserves the morphological and semantic knowledge acquired during TITAN’s large scale pretraining, while enabling TRACE to adapt the emebddings toward prognostically relevant representations.
%------------------------------------------

%------------------------------------------
\subsection{Outcome-Guided Contrastive Learning} \label{subsec:meth_OGCL}
\vspace{-1mm}
To include the inductive bias that patients with similar survival times should occupy nearby regions in the embedding space, we define a symmetric \textit{survival similarity matrix} $W\in[0,1]^{M\times M}$, where $W_{ij}$ quantifies the prognostic similarity between patients $i$ and $j$, and $M$ denotes the size of minibatch $\mathcal B\subseteq\mathcal D$. For simplicity, we first assume that all patients have observed outcomes (\textit{i.e.} $\delta_i=1, \, \forall i \in \mathcal{B}$). The objective is given as:
%--------------------------
\begin{equation}
\begin{aligned}
\mathcal{L}_{\mathrm{}}
=&-\frac{1}{2M}\sum_{i=1}^{M}
\log\left(
\frac{\sum_{j=1}^{M}W_{ij}\exp(s_{ij})}
{\sum_{j=1}^{M}\exp(s_{ij})}
\right)\\
&-\frac{1}{2M}\sum_{i=1}^{M}
\log\left(
\frac{\sum_{j=1}^{M}W_{ij}\exp(s_{ji})}
{\sum_{j=1}^{M}\exp(s_{ji})}
\right).
\end{aligned}
\label{eq:trace_loss}
\end{equation}
%--------------------------
Here, $s_{ij} = \mathbf{v}_i^\top \mathbf{u}_j / \tau$ denotes the temperature-scaled cosine similarity between image $i$ and text $j$ embeddings, where $\tau > 0$ is the temperature parameter. The first and second terms in \cref{eq:trace_loss} correspond to the image-to-text and text-to-image contrastive losses,
respectively. An ablation against a soft cross-entropy loss~\cite{khosla2020supervised}
is in the Suppl. Materials.
%------------------------------------------

%------------------------------------------
\parahead{Survival similarity matrix.} We define $W$ as a Gaussian kernel over survival ranks. Let
$\mathcal{E} = \{i \in \mathcal{D} : \delta_i = 1\}$ denote the set of patients with observed events. For each patient $i$, we define the normalized survival rank by empirical cumulative distribution function of observed
event times evaluated at $t_i$:
%--------------------------
\begin{equation}
r_i = \frac{1}{|\mathcal{E}|}\sum_{k\in\mathcal{E}} \mathds{1} [t_k \leq t_i]
\in (0,1].
\label{eq:rank}
\end{equation}
%--------------------------
Patients with shorter survivals thus receive a lower rank, while those with identical survival times receive the same rank. Ranks are computed once over the full training cohort and kept fixed, so that $W_{ij}$ does not depend on minibatch composition. The survival similarity between patients $i$ and $j$ is given as
\vspace{-2mm}
%--------------------------
\begin{equation}
W_{ij} = \exp\!\left(-\frac{(r_i - r_j)^2}{2\sigma^2}\right),
\label{eq:kernel}
\end{equation}
%--------------------------
where $\sigma > 0$ controls how strongly similarity decreases with increasing rank distance. We use normalized ranks rather than raw survival times because survivals typically follow a right-skewed distribution, where most events are concentrated at shorter survival times and the long tail includes outliers with late events. Similarity weights based on differences in raw survival
times would compress clinically meaningful differences among patients with
short survival (\textit{e.g.} 3 vs.\ 9 months) while overemphasizing differences among long-tail outliers (\textit{e.g.} 60 vs.\ 120 months). Ranks instead expand distances where events are concentrated and compress them in the long tail.  See Suppl.\ Materials for an ablation comparing rank and raw time distances, as well as different kernel formulation.
%------------------------------------------

%------------------------------------------
\subsection{Censoring-Aware Contrastive Learning}
\label{subsec:meth_censured}
Right-censored observations provide only partial information about patient
outcome: the event is known to occur only after the censoring time. Consequently survival similarity between a censured patient and other patients cannot be determined exactly.  However, if the censoring time $t_j$ of patient $j$ exceeds the observed event time $t_i$ of patient $i$, patient $j$ is known to have survived longer and can therefore contribute as a negative sample for patient $i$ \cite{lee2024toward}. To exploit this we define a \textit{comparison-eligibility mask} $A\in\{0,1\}^{M\times M}$, where $A_{ij}$ indicates whether outcome of patient $i$ can be compared with outcome patients $j$. For an uncensored patient $i$ the mask is defined as:
%-----------------
\begin{equation}
A_{ij} =
\begin{cases}
1, & \delta_j = 1,\\
1, & \delta_j = 0,\; t_j > t_i,\; q_j-r_i \geq \varepsilon,\\
0, & \text{otherwise}.
\end{cases}
\label{eq:censor_mask}
\end{equation}
%-----------------
All comparisons between uncensored patients are retained, whereas censored patients are included only when their follow-up exceeds the observed survival time of patient $i$. To avoid treating patients with potentially similar survival times as negatives, we additionally impose a margin $\varepsilon>0$ in rank space. Here $r_i$ denotes the normalized survival rank of patient $i$ and $q_j$ represents the proportion of observed event times preceding the censoring time of patient $j$, given as $ q_j=\frac{1}{|\mathcal{E}|}\sum_{k\in\mathcal E}\mathds{1}[t_k<t_j]$. The resulting censoring-aware TRACE loss is defined as:
%-----------------
\begin{equation}
\small
\begin{aligned}
\mathcal{L}_{\mathrm{TRACE}}
=&-\frac{1}{2|\mathcal{B}_u|}
\sum_{i\in\mathcal{B}_u}
\log\left(
\frac{\sum_{j=1}^{M}W_{ij}\exp(s_{ij})}
{\sum_{j=1}^{M}A_{ij}\exp(s_{ij})}
\right)\\
&-\frac{1}{2|\mathcal{B}_u|}
\sum_{i\in\mathcal{B}_u}
\log\left(
\frac{\sum_{j=1}^{M}W_{ij}\exp(s_{ji})}
{\sum_{j=1}^{M}A_{ij}\exp(s_{ji})}
\right).
\end{aligned}
\label{eq:trace_censored}
\end{equation}
%-----------------
where $M$ is the size of the minimatch $\mathcal{B}$ and $\mathcal{B}_u=\{i\in\mathcal B:\delta_i=1\}$
denotes the set of uncensored patients in the minibatch. The survival similarity weights $W_{ij}$ are computed
using \cref{eq:kernel} when $\delta_i=\delta_j=1$,
and set to zero otherwise. By incorporating censored patients despite their partial outcome information, TRACE can be trained on larger cohorts.\\
%------------------------------------------

\vspace{-2mm}
%------------------------------------------
\noindent \textbf{Hyperparameters:} We use $\sigma=0.20$, $\epsilon=\sigma$, and a fixed temperature $\tau=0.0497$, and train with AdamW using linear warmup and cosine
decay. See Sup. Materials for additional training details and hyperparameter optimization.

\vspace{-1mm}
%=======================================
%  SECTION: Experiments
%=======================================
\section{Experiments and Results}
\label{sec:experiments}
\vspace{-1mm}

%----------------------
\subsection{Experimental Setup and Datasets}
\label{sec:dataset}
\vspace{-1mm}
%-------------------------------
\noindent\textbf{Experimental set-up.} We evaluate TRACE through downstream survival prediction across five cancer types. For each cancer, a TRACE adapter is trained independently using the corresponding development cohort. Following training, TRACE is used as a frozen encoder to extract slide-level representations for downstream survival predictions. Each development cohort is partitioned at the patient level into training (70\%), validation (15\%), and held-out test (15\%) sets, with TRACE training restricted to the training and validation partitions.  Due to limited data availability, the downstream survival prediction models for TRACE and all baselines are trained on the same training and validation sets as used for TRACE training. Consequently, performance on the training and validation development sets is non-informative; we therefore report results exclusively on held-out test sets and independent external cohorts, neither of which are used during TRACE training or downstream survival model development.
%-----------------------

%-----------------------
\parahead{Development Cohorts.} The five cancer types inlcude: non-small cell lung cancer (NSCLC), colorectal cancer (CRC), breast cancer (BRCA), glioblastoma (GBM), and head and neck squamous cell carcinoma (HNSC). For NSCLC and CRC, we combine data from the Prostate, Lung, Colorectal and Ovarian (PLCO) Cancer Screening Trial~\citep{zhu2013prostate} and The Cancer Genome Atlas (TCGA)~\citep{weinstein2013cancer}. The breast cancer cohort comprises PLCO and primary tumor slides from AURORA~\citep{garciarecio2023aurora}, while GBM and HNSC are sourced from TCGA-GBM and TCGA-HNSC, respectively. The development cohorts include 8,136 WSIs from 3,761 patients.
%-----------------------

%-----------------------
\parahead{External Cohorts.} We evaluate TRACE on eight external cohorts covering all five cancer types. These include CPTAC-LUAD and CPTAC-LUSC~\cite{edwards2015cptac}, along with in-house US-LUAD and US-LUSC cohorts for lung cancer; SurGen~\citep{myles2025surgen} for CRC; in-house US-GBM for glioblastoma; HANCOCK~\citep{dorrich2025hancock} for HNSCC; and TCGA-BRCA for breast cancer. The external evaluation encompasses 4,482 WSIs from 2,902 patients. An overview of all cohorts is provided in \Cref{fig:overview}, with further details in the Suppl. Materials.
%-----------------------

%-----------------------
\parahead{Survival Prediction and Baselines.}  
 To evaluate the quality of the learned representations, we compare TRACE against the original TITAN model on downstream survival prediction. Both models are used as frozen image encoders to extract slide-level embeddings, which are then used to train cancer-specific survival prediction models. We employ a linear Cox proportional hazards (Cox PH) model as the prediction head, using identical training data, model configurations, and evaluation protocols for TRACE and TITAN. We deliberately use a simple linear survival model to isolate the contribution of the learned representations from downstream model complexity. This is also consistent with the evaluation strategy used in the original TITAN study \cite{ding2025multimodal}. To assess the contribution of outcome-guided contrastive learning, we compare TRACE against two contrastive baselines: \textit{vanilla} CLIP~\cite{radford2021learning} and \textit{multi-positive} CLIP (mp-CLIP). Both baselines follow the same training protocol as TRACE with the loss function given by \cref{eq:trace_censored}. The only difference is in the definition of the similarity matrix $W_{ij}$ in \cref{eq:kernel}. Vanilla CLIP treats only matched image--text pairs as positives, $W_{ij} = \mathds{1}[i=j]$, whereas mpCLIP additionally treats patients with identical survival times as positives, $W_{ij} = \mathds{1}[t_i = t_j]$.
 %-----------------------

%-----------------------
\parahead{Evaluation Metric.}
We evaluate TRACE through downstream survival prediction, embedding geometry, and institution-specific bias. Survival is assessed with Harrell's
C-index~\citep{harrell1982evaluating}, where higher values indicate better performance. For calibration we use the integrated
Brier score (IBS)~\citep{graf1999ibs}, distributional divergence for
calibration (DDC)~\citep{kamran2021dcs} and D-calibration
mean absolute error (MAE)~\citep{haider2020isd}, where lower values indicate better performance for all three metrics. Risk stratification is evaluated using median-stratified Kaplan–Meier survival curves, with statistical significance assessed by the log-rank test. Institution-specific bias is measured as the balanced accuracy of a linear probe predicting the submitting center, where lower values indicate less bias. The confidence intervals are estimated from 2000 patient-level bootstrap replicates. The metric definitions are in Suppl. Materials.
%-----------------------

%=======================================
% SECTION RESULTS
%=======================================
\subsection{Qualitative Assessment of Embeddings}
\label{sec:qualitative}
\vspace{-1mm}
We first examine the quality of the embeddings learned by TRACE. \Cref{fig:umap_resnet_giga_titan_trace} shows UMAP projections of frozen slide embeddings for colorectal cancer, colored by survival group.  The embeddings from TITAN and Prov-GigaPath form dense cluster in which patients from all survival groups are intermixed, offering little benefit over the baseline ResNet-50 model.  In contrast, TRACE embeddings show clearer prognostic organization, forming a continuous gradient from low- to high-risk patients. Similar trends are observed for other cancer types (Suppl.~Mat.), particularly those with larger training cohorts, such as breast and lung cancer. For GBM and HNSC, TRACE shows not clear visual benefit, which can be attributed to substantially smaller training cohorts. Overall, these results suggest that TRACE can learn features of prognostic relevance.
%--------------------------------------

%--------------------------------------
\begin{table*}[t]
\vspace{-3mm}
    \centering
    \small
    \setlength{\tabcolsep}{4pt}
    \begin{tabular}{llcccc@{\hspace{10pt}}|c}
        \toprule
        & Cancer / cohort ($\#$ Patients / $\#$ events) & TITAN & Vanilla CLIP & mp-CLIP & TRACE
        & $\Delta$ \\
        \midrule
        \multirow{6}{*}{\rotatebox{90}{Held-out}}
        & NSCLC – TCGA+PLCO (184 / 85) & $0.631 \pm 0.032$ & $\mathbf{0.661 \pm 0.034}$
          & \underline{$0.641 \pm 0.032$} & $0.613 \pm 0.032$ & $-0.018$ \\
        & CRC – TCGA+PLCO (194 / 81) & $\mathbf{0.641 \pm 0.033}$ & $0.589 \pm 0.036$
          & $0.581 \pm 0.038$ & \underline{$0.626 \pm 0.036$} & $-0.015$ \\
        & GBM – TCGA (63 / 53) & $\mathbf{0.559 \pm 0.058}$ & \underline{$0.554 \pm 0.060$}
          & $0.492 \pm 0.057$ & $0.552 \pm 0.050$ & $-0.007$ \\
        & HNSC – TCGA (67 / 31) & \underline{$0.523 \pm 0.070$} & $0.518 \pm 0.062$
          & $0.480 \pm 0.066$ & $\mathbf{0.570 \pm 0.072}$ & $+0.047$ \\
        & Breast – PLCO+AURORA (154 / 60) & $0.563 \pm 0.044$ & $0.548 \pm 0.044$
          & $\mathbf{0.648 \pm 0.040}$ & \underline{$0.614 \pm 0.040$} & $+0.051$ \\
        \cmidrule{2-7}
        & Mean (5) & \underline{$0.583 \pm 0.022$} & $0.574 \pm 0.021$
          & $0.568 \pm 0.022$ & $\mathbf{0.595 \pm 0.021}$ & $+0.012$ \\
        \midrule
        \multirow{9}{*}{\rotatebox{90}{External}}
        & CPTAC-LUAD (205 / 54) & $0.590 \pm 0.046$ & $0.590 \pm 0.050$
          & \underline{$0.594 \pm 0.045$} & $\mathbf{0.663 \pm 0.039}$ & $+0.073$ \\
        & CPTAC-LUSC (191 / 53) & \underline{$0.566 \pm 0.045$} & $0.540 \pm 0.045$
          & $0.558 \pm 0.048$ & $\mathbf{0.613 \pm 0.042}$ & $+0.047$ \\
        & US-LUAD (95 / 38) & $0.583 \pm 0.050$ & $0.569 \pm 0.052$
          & \underline{$0.634 \pm 0.052$} & $\mathbf{0.675 \pm 0.051}$ & $+0.092$ \\
        & US-LUSC (102 / 55) & $0.626 \pm 0.036$ & \underline{$0.652 \pm 0.039$}
          & $0.636 \pm 0.036$ & $\mathbf{0.660 \pm 0.036}$ & $+0.034$ \\
        & SurGen-CRC (422 / 160) & \underline{$0.664 \pm 0.023$} & $0.629 \pm 0.025$
          & $0.656 \pm 0.025$ & $\mathbf{0.691 \pm 0.022}$ & $+0.027$ \\
        & US-GBM (141 / 42) & $0.600 \pm 0.050$ & \underline{$0.655 \pm 0.049$}
          & $0.615 \pm 0.045$ & $\mathbf{0.671 \pm 0.048}$ & $+0.071$ \\
        & Hancock-HNSC (685 / 189) & \underline{$0.635 \pm 0.022$} & $0.604 \pm 0.022$
          & $0.634 \pm 0.021$ & $\mathbf{0.657 \pm 0.022}$ & $+0.022$ \\
        & TCGA-BRCA (1061 / 146) & $0.568 \pm 0.031$ & $0.554 \pm 0.029$
          & \underline{$0.612 \pm 0.028$} & $\mathbf{0.613 \pm 0.027}$ & $+0.045$ \\
        \cmidrule{2-7}
        & Mean (8) & $0.604 \pm 0.014$ & $0.599 \pm 0.014$
          & \underline{$0.617 \pm 0.014$} & $\mathbf{0.655 \pm 0.014}$ & $\mathbf{+0.051}$ \\
        \bottomrule
    \end{tabular}
    \vspace{-1mm}
    \caption{\textbf{Survival prediction performance.} C-index (mean $\pm$ SD
    over 2{,}000 patient-level bootstrap resamples) of Cox-PH
    models trained on frozen embeddings from each encoder, on held-out test sets
    and external cohorts. Mean rows average the C-index across cohorts within
    each bootstrap iteration. $\Delta$ denotes the difference between TRACE and
    TITAN. Best:\textbf{bold}, second-best
    \underline{underlined}.}
    \label{tab:cindex_sd}
    \vspace{-1mm}
\end{table*}
\vspace{-1mm}
%--------------------------------------

%--------------------------------------
\subsection{Survival Prediction}
\label{sec:survival}
\vspace{-1mm}
We next evaluate whether the TRACE embeddings translates into improved downstream survival prediction. As shown in \Cref{tab:cindex_sd}, TRACE achieves the highest C-index across all eight external cohorts, improving over TITAN by +0.022 to +0.092 (mean improvement of 7\%) and outperforming both contrastive baselines. The gains also hold for GBM and HNSC (+0.071 and +0.022) despite no visible benefits in the UMAP plots. On the held-out test sets, the results are more variable. TRACE achieves the highest mean C-index (0.595 vs. 0.583 for TITAN), with clear gains for HNSC and BRCA, whereas TITAN performs slightly better for lung, colorectal, and brain cancer, with differences within one standard deviation. The held-out test sets contain data from the same institutions used in the downstream task training, so the models can potentially exploit site-specific signals \cite{howard2021impact}. We show in \Cref{sec:center} that the cohorts where TITAN outperforms TRACE are the cohorts where TITAN exhibits more site-specific bias. Interestingly, mp-CLIP outperforms TITAN in 5 out of 8 external cohorts, while the vanilla CLIP outperforms it in 2 cases. This suggests that contrastive learning combining diagnostic images with the text description of patient future outcomes, rather than diagnostic text alone, can improve performance of downstream prognostic models, while the inductive bias of TRACE provide additional improvements.

\begin{figure}[t]
    \centering
    \vspace{-3mm}
    \includegraphics[width=0.95\linewidth]{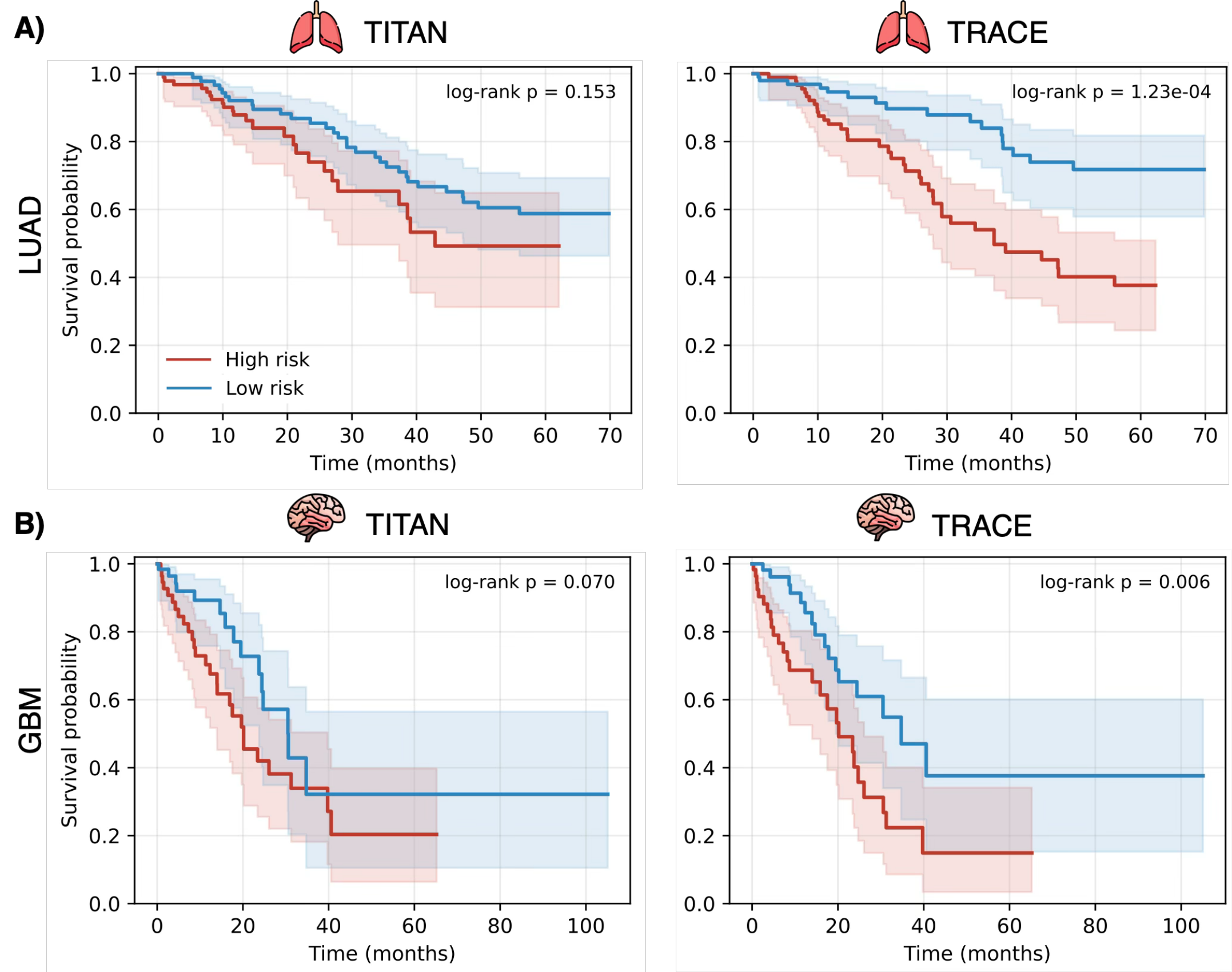}
    \vspace{-3mm}
    \caption{
    \textbf{Kaplan–Meier survival curves.} Comparison of TITAN and TRACE on external cohorts (A) CPTAC-LUAD and (B) US-GBM. Patients are stratified by median predicted risk score. Shaded regions indicate 95\% confidence intervals. TRACE provides better risk stratification on external cohorts.  
    }    
    \label{fig:km_selected}
\end{figure}

We further evaluate risk stratification using Kaplan–Meier survival curves (\Cref{fig:km_selected}). TRACE achieves significantly better separation of high- and low-risk groups than TITAN on the external CPTAC-LUAD (log-rank $p = 1.23 \times 10^{-4}$ vs. $0.153$) and US-GBM (p = 0.006 vs. 0.070) cohorts.  Across all eight external cohorts, TRACE yields lower log-rank $p$-values than TITAN (see Suppl. Materials).
%--------------------------------------

%--------------------------------------
\subsection{Calibration}
\label{sec:calibration}
\vspace{-1mm}
Calibration assesses how well model’s predictions align with the observed event distribution. \Cref{tab:calibration} reports IBS, DDC and MAE averaged across the external and held-out datasets, respectively. TRACE outperforms TITAN across all matrices on both external and held-out sets.  Relative to TITAN, it reduces DDC by 73\% (held-out) and 53\% (external); IBS by 7\% (held-out) and 15\% (external); and MEA by 50\% (held-out) and 25\% (external). Vanilla CLIP and mp-CLIP also improve calibration over TITAN, underscoring the benefit of outcome-guided contrastive learning. Cohort-specific D-calibration plots are in the Suppl. Material. These results demonstrate that the improved prognostic discrimination of TRACE is accompanied also by better overall calibration. 
%--------------------------------------

%~~~~~~~~~~~~~~~~~~~~~~~~~~~~~~~~~~~~~~~~~~~~~~~~~
%~~~~~~~~~~~~~~~~~~~~~~~~~~~~~~~~~~~~~~~~~~~~~~~~~

%--------------------------------------
% \vspace{-6mm}
\subsection{Institution-Specific Bias}
\label{sec:center}
\vspace{-1mm}
As observed in \cref{tab:cindex_sd}, TITAN outperforms TRACE on several held-out test sets, particularly those containing TCGA data, despite consistently lower performance on external cohorts. Previous work has demonstrated that TCGA histopathology images contain site-specific signatures that can introduce spurious associations with clinical outcomes and inflate predictive performance \cite{howard2021impact}. To investigate whether such biases contribute to the observed discrepancy, we train linear probes on frozen TITAN and TRACE embeddings to predict the tissue submitting center. To measure how strongly center membership predict survival we also train Cox model on the submitting center alone. \\
%----------
%---------
As shown in \Cref{tab:center}, TRACE consistently reduces center-prediction accuracy across all five cancer types. The largest reductions occur for lung (balanced accuracy $0.704 \to 0.553$) and colorectal cancer ($0.818 \to 0.687$), which are the cohorts where TITAN outperform TRACE and where center membership alone predicts survival (center-only C-index $0.556$ and $0.650$). Conversely, for breast cancer, whose internal cohort is drawn from PLCO rather than TCGA, center information is low for both models and unrelated to survival (C-index $0.493$, $p = 0.82$), and TRACE outperforms TITAN. For all cancer types, probe accuracy remains above chance ($1/K$), indicating that TRACE reduces but does not completely eliminate center information. Interestingly, TRACE achieves this without using any explicit debiasing strategy. This suggests that aligning diagnostic images with outcome text helps the model prioritize prognostic features over institution-specific signatures, which in turn supports better generalization to unseen cohorts.
%--------------------------------------

% \vspace{2mm}
%--------------------------------------
\parahead{Ablations and additional results.} The Suppl. Material section reports ablations of the main design choices of TRACE: (1)~the
survival distance used in the similarity kernel, comparing normalized ranks, raw survival times in months, and log-transformed survival times; (2)~the kernel shape, replacing the Gaussian with a Laplacian kernel; (3)~the projection-head architecture, including variants with residual connections; (4)~the loss formulation, comparing the weighted-positive objective with a soft cross-entropy variant; and (5)~the kernel bandwidth $\sigma$ ablation. Together, these experiments support the design choices described in \cref{sec:method}. The Sup. Material also provides per-cohort UMAP projections, Kaplan--Meier curves, and calibration plots for all cancer types and cohorts.

% subsection

% %~~~~~~~~~~~~~~~~~~~~~~~~~~~~~~~~~~~~~~~~~~~~~~~~~
% \begin{figure}[t]
%     \centering
%     \vspace{-3mm}
%     \includegraphics[width=0.95\linewidth]{figures/KM_selected.pdf}
%     \vspace{-2mm}
%     \caption{
%     \textbf{Kaplan–Meier survival curves.} Comparison of TITAN and TRACE on external cohorts (A) CPTAC-LUAD and (B) US-GBM. Patients are stratified by median predicted risk score. Shaded regions indicate 95\% confidence intervals. TRACE provides better risk stratification on external cohorts.  
%     }    
%     \label{fig:km_selected}
% \end{figure}
% %~~~~~~~~~~~~~~~~~~~~~~~~~~~~~~~~~~~~~~~~~~~~~~~~~

%~~~~~~~~~~~~~~~~~~~~~~~~~~~~~~~~~~~~~~~~~~~~~~~~

\begin{table}[t]
\vspace{-4mm}
    \centering
    \small
    \setlength{\tabcolsep}{3.5pt}
    \begin{tabular}{@{}lcccccc@{}}
        \toprule
        & \multicolumn{3}{c}{Held-out} & \multicolumn{3}{c}{External} \\
        \cmidrule(lr){2-4}\cmidrule(lr){5-7}
        Model & IBS$\downarrow$ & DDC$\downarrow$ & MAE$\downarrow$
              & IBS$\downarrow$ & DDC$\downarrow$ & MAE$\downarrow$ \\
        \midrule
        TITAN        & \underline{0.222} & 0.165 & 0.054
                     & 0.265 & 0.146 & 0.093 \\
        Vanilla CLIP & 0.233 & 0.122 & 0.054
                     & 0.249 & 0.106 & \textbf{0.069} \\
        mp-CLIP      & 0.234 & \underline{0.087} & \underline{0.037}
                     & \underline{0.248} & \underline{0.092} & 0.071 \\
        TRACE        & \textbf{0.207} & \textbf{0.045} & \textbf{0.027}
                     & \textbf{0.225} & \textbf{0.069} & \underline{0.070} \\
        \bottomrule
    \end{tabular}
    % \vspace{2pt}
\caption{\textbf{Calibration of survival predictions.} IBS, DDC, and
D-calibration MAE of the Cox PH models, computed as the
mean across the held-out test sets and external cohorts, respectively.
Lower is better ($\downarrow$). Best: \textbf{bold}, second best \underline{underlined}.}
    \label{tab:calibration}
\end{table}
%~~~~~~~~~~~~~~~~~~~~~~~~~~~~~~~~~~~~~~~~~~~~~~~~

%~~~~~~~~~~~~~~~~~~~~~~~~~~~~~~~~~~~~~~~~~~~~~~~~~
%~~~~~~~~~~~~~~~~~~~~~~~~~~~~~~~~~~~~~~~~~~~~~~~~~
\vspace{2mm}
\begin{table}[t]
  \centering
  \footnotesize
  \setlength{\tabcolsep}{2.5pt}
  \begin{tabular}{lccc | cc}
    \toprule
    & & \multicolumn{2}{c}{\textbf{Site predictability} $\downarrow$}
    & \multicolumn{2}{c}{\textbf{Site--survival association}} \\
    \cmidrule(lr){3-4}
    \cmidrule(lr){5-6}
    Cancer & $K$
    & TITAN & TRACE
    & C-index & LR $p$ \\
    \midrule
    NSCLC & 14
      & $0.704 \pm 0.05$ & $\mathbf{0.553 \pm 0.04}$
      & $0.556 \pm 0.032$ & $<$0.001 \\
    CRC   & 8
      & $0.818 \pm 0.07$ & $\mathbf{0.687 \pm 0.04}$
      & $0.650 \pm 0.043$ & 0.060 \\
    GBM   & 6
      & $0.754 \pm 0.02$ & $\mathbf{0.731 \pm 0.03}$
      & $0.547 \pm 0.030$ & 0.050 \\
    HNSC  & 6
      & $0.722 \pm 0.06$ & $\mathbf{0.656 \pm 0.05}$
      & $0.570 \pm 0.023$ & 0.007 \\
    BRCA  & 10
      & $0.282 \pm 0.03$ & $\mathbf{0.243 \pm 0.03}$
      & $0.493 \pm 0.033$ & 0.82 \\
    \bottomrule
  \end{tabular}
  % \vspace{2pt}
  \caption{\textbf{Site-specific signatures.} \emph{Site predictability}:
    balanced accuracy of a linear probe predicting the submitting site from
    frozen embeddings; lower values indicate less site information (chance
    level: $1/K$, with $K$ sites). \emph{Site--survival association}:
    C-index and likelihood-ratio $p$-value of a Cox model using the
    submitting site as the sole covariate. Mean $\pm$ SD over
    5-fold cross-validation.}
  \label{tab:center}
\end{table}
%~~~~~~~~~~~~~~~~~~~~~~~~~~~~~~~~~~~~~~~~~~~~~~~~~

% \vspace{-3mm}
\section{Conclusion}
\label{sec:conclusion}
\vspace{-1mm}
We introduced TRACE, a contrastive learning framework that learns
prognostically relevant features by aligning pathology images with
descriptions of patients' clinical outcomes rather than their diagnostic content alone. Its soft contrastive targets encode the inductive bias that patients with similar outcomes should lie close in the embedding space. Evaluated across five cancer types and eight external cohorts, TRACE improves survival prediction and risk stratification, achieves better calibration, and reduces institution-specific bias. While the current framework focuses on survival outcomes, future work could incorporate richer clinical descriptions, including treatment response, disease recurrence, and metastasis onset, to learn more comprehensive prognostic representations. Although demonstrated on histopathology images, the proposed framework can be extended to other medical imaging modalities, such as radiology. The code will be made publicly available following the review process.

\newpage
\section*{LLM Usage Statement}
\label{sec:llm_usage}
We used Claude (Anthropic) and ChatGPT (OpenAI) to edit and refine
author-written text, including improving clarity, grammar, and wording. Claude was also used to help identify candidate references and format
tables; all cited works were verified and corrected by the authors. Claude Code was used to assist with parts of the code implementation; all
code was reviewed and tested by the authors. All scientific content,
including the method, experiments, results, and their interpretation, was
conceived and produced by the authors, who take full responsibility for the
paper.

% We disclose our use of LLMs in accordance with the CVPR 2027 LLM policy.
% In this work, we used ChatGPT (OpenAI) and Claude (Anthropic)
% to edit and refine author-written text, including the related
% work section, to refine author-created figures, and to obtain
% reviewer-style feedback on the manuscript.
% We used Claude Code (Anthropic) to generate portions of the
% implementation code reviewed by the authors.
% We did not use LLM tools to develop research ideas or hypotheses, formulate claims or conclusions, design experiments, analyze results, or create or annotate data. We have reviewed all LLM-assisted work edited text and figures
% were checked by the authors, and all generated code was
% reviewed, edited, and tested before use.
% We take full responsibility for the accuracy and integrity of the final content of this work.

%unsrtnat

{
    \small
    \bibliographystyle{ieeenat_fullname}
    \bibliography{trace}
}

% \input{trace_sec/X_suppl}
\clearpage
\setcounter{page}{1}
\maketitlesupplementary

\renewcommand{\floatpagefraction}{0.8}
\renewcommand{\dblfloatpagefraction}{0.8}

\makeatletter
\newcommand{\blfootnote}[1]{%
  \begingroup
  \renewcommand{\thefootnote}{*}\footnote{#1}%
  \addtocounter{footnote}{-1}%
  \endgroup
}
\makeatother

%===========================================
%  Sec:DATASETS
%===========================================
\section{Datasets and Data Preprocessing} \label{sec:supp_cohorts}
\Cref{tab:data_cohorts} summarizes all cohorts used in this study, including
the development, held-out test, and external test cohorts, with the number
of patients, slides, and events, and the proportion of censored patients.
%--------------------------------

%--------------------------------
\parahead{Data sources:} We use publicly available cohorts from TCGA~\cite{weinstein2013cancer}, PLCO~\cite{zhu2013prostate},
AURORA~\cite{garciarecio2023aurora}, CPTAC~\cite{edwards2015cptac}, SurGen~\cite{myles2025surgen}, and HANCOCK~\cite{dorrich2025hancock}, together with three private cohorts (US-LUAD, US-LUSC, and US-GBM) collected at a US academic medical center under institutional review board approval with a waiver of informed consent.
%--------------------------------

%--------------------------------
\parahead{Study design:} For each cancer type, the development cohort is split into training (70\%), validation (15\%), and held-out test (15\%) sets at the patient level, stratified by event status and survival time. The training and validation sets are used to train TRACE and all downstream models. Model performance is reported exclusively on the held-out test sets and the external cohorts, neither of which is used during training. For patients with multiple slides the following strategy is used: during training, each slide is treated as a separate sample paired with the outcome description of its patient, whereas at evaluation, slide-level risk predictions are averaged to obtain a single risk score per patient.

%--------------------------------

%--------------------------------
\parahead{Clinical endpoints:} Overall survival (OS) is the primary endpoint for all survival analyses. PLCO and AURORA provide OS only, whereas TCGA additionally provides disease-free interval (DFI), and progression-free interval (PFI)~\cite{liu2018tcgacdr}, and, for a subset of patients, recurrence and treatment information. When available, this information is included in the outcome text templates (\Cref{tab:supp_templates}). Follow-up in the HANCOCK cohort is limited to five years, so all patients are censored after 60 months.
%--------------------------------

%--------------------------------
\parahead{Data preprocessing:} 
\label{sec:supp_preprocessing}
TRACE training uses paired WSIs and outcome descriptions, whereas the downstream tasks use WSIs only. Each modality is preprocessed as follows:

\vspace{2mm}
%--------------------------
\noindent \textit{(A) Slide processing.} WSIs are processed with the TRIDENT framework~\cite{zhang2025trident}: tissue is segmented, and non-overlapping $512 \times 512$ patches are extracted at $20\times$ magnification. Patch features are extracted with CONCH~v1.5~\cite{lu2024conch}, TITAN's patch
encoder, and aggregated into slide-level embeddings with the frozen TITAN slide encoder~\cite{ding2025multimodal}. 

\vspace{2mm}
%--------------------------
\noindent\textit{(B) Outcome text templates.} Each slide is paired withe one natural-language caption describing patient's clinical outcome (e.g. overall survival) and available clinical information (e.g. age, sex, stage, and cancer type). Outcome descriptions are encoded with the frozen TITAN text encoder. \Cref{tab:supp_templates} shows example templates for patients with observed events ($\delta_i = 1$) and censored patients ($\delta_i = 0$), and for patients with additional clinical endpoints, such as disease-free interval or recurrence. When some information is unavailable for a patient, the corresponding phrases are omitted from the text. Each template has several paraphrased variants, which are sampled during training.  The full template bank will be released with the code.
%--------------------------

%~~~~~~~~~~~~~~~~~~~~~~~~~~~~~~~~~~~~~~~~~~~~~~~~~~~~~~~~~~~~~~~~~~~~~~~~~~~~~
\begin{table*}[t]
\centering
\small
\setlength{\tabcolsep}{3.2pt}
\caption{\textbf{Overview of cohorts.} Number of whole-slide images (WSI), patients (Pat.), and events (Ev.) for each cohort. Development cohorts are split at the patient level into training, validation, and held-out test sets; the training and validation sets are used to train TRACE and the
downstream survival models, whereas the held-out test sets and external cohorts are never seen during training and are used only for evaluation. Cens.\ (\%) is the percentage of censored patients across all splits of a cohort. Rows in \emph{italics} give totals per cancer type.}
\vspace{-1mm}
\label{tab:data_cohorts}
\begin{tabular}{ll rrr rrr rrr r}
\toprule
 & & \multicolumn{6}{c}{Used in training} & \multicolumn{3}{c}{Never seen in training} & \\
\cmidrule(lr){3-8}\cmidrule(lr){9-11}
 & & \multicolumn{3}{c}{Train} & \multicolumn{3}{c}{Validation} & \multicolumn{3}{c}{Held-out Test} & \\
\cmidrule(lr){3-5}\cmidrule(lr){6-8}\cmidrule(lr){9-11}
Cancer & Cohort & WSI & Pat. & Ev. & WSI & Pat. & Ev. & WSI & Pat. & Ev. & Cens.\,(\%) \\
\midrule
\multicolumn{12}{l}{\textit{Development cohorts}} \\
Lung & PLCO & 589 & 187 & 132 & 140 & 43 & 33 & 143 & 47 & 33 & 29 \\
 & TCGA-LUAD/LUSC & 713 & 663 & 261 & 170 & 141 & 52 & 155 & 137 & 52 & 61 \\
 & \textit{Total} & \textit{1,302} & \textit{850} & \textit{393} & \textit{310} & \textit{184} & \textit{85} & \textit{298} & \textit{184} & \textit{85} & \textit{54} \\
\addlinespace[2pt]
Colorectal & PLCO & 1,968 & 529 & 296 & 375 & 107 & 62 & 408 & 111 & 68 & 43 \\
 & TCGA-COAD/READ & 392 & 389 & 87 & 90 & 87 & 19 & 86 & 83 & 13 & 79 \\
 & \textit{Total} & \textit{2,360} & \textit{918} & \textit{383} & \textit{465} & \textit{194} & \textit{81} & \textit{494} & \textit{194} & \textit{81} & \textit{58} \\
\addlinespace[2pt]
Brain & TCGA-GBM & 609 & 271 & 231 & 128 & 55 & 47 & 123 & 63 & 53 & 15 \\
\addlinespace[2pt]
Head \& Neck & TCGA-HNSC & 329 & 315 & 146 & 69 & 67 & 31 & 73 & 67 & 31 & 54 \\
\addlinespace[2pt]
Breast & PLCO & 2,035 & 715 & 255 & 436 & 150 & 53 & 428 & 145 & 52 & 64 \\
 & AURORA (primary) & 45 & 37 & 29 & 8 & 5 & 4 & 11 & 9 & 8 & 18 \\
 & \textit{Total} & \textit{2,080} & \textit{752} & \textit{284} & \textit{444} & \textit{155} & \textit{57} & \textit{439} & \textit{154} & \textit{60} & \textit{62} \\
\cmidrule(lr){1-12}
\multicolumn{2}{l}{\textbf{All internal}} & 6,680 & 3,106 & 1,437 & 1,416 & 655 & 301 & 1,427 & 662 & 310 & 54 \\
\midrule
\multicolumn{12}{l}{\textit{External cohorts}} \\
Lung & CPTAC-LUAD & \multicolumn{6}{c}{--} & 927 & 205 & 54 & 74 \\
 & CPTAC-LUSC & \multicolumn{6}{c}{--} & 979 & 191 & 53 & 72 \\
 & US-LUAD & \multicolumn{6}{c}{--} & 95 & 95 & 38 & 60 \\
 & US-LUSC & \multicolumn{6}{c}{--} & 102 & 102 & 55 & 46 \\
Colorectal & SurGen & \multicolumn{6}{c}{--} & 422 & 422 & 160 & 62 \\
Brain & USA-GBM & \multicolumn{6}{c}{--} & 141 & 141 & 42 & 70 \\
Head \& Neck & HANCOCK & \multicolumn{6}{c}{--} & 685 & 685 & 189 & 72 \\
Breast & TCGA-BRCA & \multicolumn{6}{c}{--} & 1,131 & 1,061 & 146 & 86 \\
\cmidrule(lr){1-12}
\multicolumn{2}{l}{\textbf{All external}} & \multicolumn{6}{c}{--} & 4,482 & 2,902 & 737 & 75 \\
\bottomrule
\end{tabular}
\end{table*}
%~~~~~~~~~~~~~~~~~~~~~~~~~~~~~~~~~~~~~~~~~~~~~~~~~~~~~~~~~~~~~~~~~~~~~~~~~~~~~
%~~~~~~~~~~~~~~~~~~~~~~~~~~~~~~~~~~~~~~~~~~~~~~~~~~~~~~~~~~~~~~
\begin{table*}[]
\centering
\small
\setlength{\tabcolsep}{5pt}
\caption{\textbf{Outcome text templates.} Representative templates for patients with observed events ($\delta_i = 1$) and censored patients ($\delta_i = 0$), depending on the available clinical endpoints and variables. Templates are filled with patient-specific values, and phrases with unavailable information are omitted. Each template has several paraphrased variants. The full template bank will be released with the code. OS: overall survival, DFI: disease-free interval, PFI: progression-free interval }
\vspace{-2mm}
\begin{tabular}{@{}l c >{\raggedright\arraybackslash}p{0.68\textwidth}@{}}
\toprule
Available information & $\delta_i$ & Example template \\
\midrule
OS, DFI, PFI & 1 & \texttt{Whole slide image showing \{organ\} cancer, disease-free for \{dfi\_time\} months, progressed at \{pfi\_time\} months, died from cancer at \{os\_time\} months} \\
OS, DFI, PFI & 0 & \texttt{Whole slide image showing \{organ\} cancer, recurrence at \{dfi\_time\} months, progression at \{pfi\_time\} months, survived at least \{os\_time\} months, then contact was lost} \\
\addlinespace
OS, DFI, clinical & 1 & \texttt{Patient \{age\}-year-old \{gender\} diagnosed with stage \{stage\} \{organ\} \{histological\_type\}, grade \{grade\}, treatment \{treatment\_outcome\}, recurrence at \{dfi\_time\} months, overall survival \{os\_time\} months} \\
OS, DFI, clinical & 0 & \texttt{Patient \{age\}-year-old \{gender\} diagnoesed with stage \{stage\} \{organ\} \{histological\_type\}, grade \{grade\}, initial \{treatment\_outcome\}, recurrence at \{dfi\_time\} months, survived at least \{os\_time\} months, then contact was lost} \\
\bottomrule
\end{tabular}
\label{tab:supp_templates}
\end{table*}
%~~~~~~~~~~~~~~~~~~~~~~~~~~~~~~~~~~~~~~~~~~~~~~~~~~~~~~~~~~~~~~
%============================================

%===========================================
%  Sec:IMPLEM. DETAILS
%===========================================
\section{Implementation details}\label{sec:supp_implementation}
%------------------------------------
\parahead{TRACE architecture:}
TRACE uses two modality-specific projection heads that map the frozen TITAN image and text embeddings into a shared embedding space. Each head is a four-layer MLP with widths $768 \rightarrow 704 \rightarrow 1536
\rightarrow 704 \rightarrow 640$, with layer normalization,  ReLU activations, and dropout ($p = 0.2$) after each hidden layer and Xavier initialization. The outputs are L2-normalized before computing the contrastive objective. Each head has approximately 3.2M parameters. During the whole process, TITAN's image and text encoders remain frozen. The layer widths were selected with Optuna~\cite{akiba2019optuna} optimized for contrastive loss and a c-index on the validation set; the downstream survival model was not used during this search. We compare alternative projection-head architectures, including residual variants, in \Cref{sec:supp_ablation}.
%------------------------

%------------------------
\parahead{Batch construction:} TRACE is trained separately for each cancer type. To ensure that each minibatch spans the full range of survival outcomes and contains both observed and censored patients, we use a stratified sampler. Survival times are divided into four quartile bins ($\le 21$, $22$--$82$, $83$--$222$, and $\ge 223$ months), defined once by pooling the training splits of all five cancer types. From each populated bin, the sampler draws up to $8$ patients with observed events ($\delta_i = 1$) and up to $8$ censored patients ($\delta_i = 0$), yielding up to $64$ patients per batch ($40$ for brain and $32$ for head and neck cancer, where some bins contain fewer patients). The sampler is re-seeded every epoch, so that the grouping of patients into batches changes across
epochs. The bins affect only batch composition; the targets $W_{ij}$ and the comparability mask $A_{ij}$ are computed from per-cancer survival ranks. Alternatively, the bins could be defined per cancer type, which may better reflect each cancer's survival distribution but requires a separate sampler configuration for each cancer type.
The vanilla CLIP and mp-CLIP baselines use the same sampler.
%------------------------

%------------------------
\parahead{Optimization and Model Selection:} We use AdamW with a
learning rate of $1.12 \times 10^{-4}$, weight decay of
$1.5 \times 10^{-5}$, and gradient-norm clipping at $0.8$, in full
precision, with a linear warmup followed by cosine decay. The contrastive temperature is fixed at $\tau = 0.0497$, selected with Optuna~\cite{akiba2019optuna} on a subset of the training and validation data. Because the Gaussian kernel is never exactly zero, pairs with $W_{ij} \le 10^{-8}$ are set to zero and treated as negatives. The kernel bandwidth is set to $\sigma = 0.20$ and the censoring margin to $\varepsilon = \sigma $, both selected on the validation set and fixed for all cancer types before evaluation on the held-out and external cohorts. Training is stopped early (patience of $35$ epochs) based on in-batch retrieval recall on the validation set, where the retrieval targets for each model are the positives defined by its own contrastive objective; for TRACE, these are pairs with $W_{ij} \ge 0.3$. The same optimization and selection protocol is used for the vanilla CLIP and mp-CLIP baselines.
% !!! TODO: Include these for reubuttle: Checkpoint selection is decoupled from the stopping criterion: we select the checkpoint that maximizes the C-index of a lightweight probe on validation data, in which an $\ell_2$-regularized linear Cox model is fit on $60\%$ of the validation embeddings and evaluated on the remaining $40\%$. (TODO: Mention the model selection after rebuttle) !!!
%-------------------------------------

%-------------------------------------
\parahead{Computing hardware:}
All experiments were run on a workstation with two NVIDIA GeForce RTX 4090 GPUs (24~GB each), an AMD Ryzen Threadripper PRO 5955WX CPU, and 251~GB RAM. Because the encoders are frozen and slide features are pre-extracted, each cancer-specific model fits on a single GPU. 
%-------------------------------------
%===========================================

%===========================================
%  Sec:EVAL PROTOCOLS
%===========================================
\section{Evaluation protocols}
This section describes how the frozen embeddings are evaluated for the downstream survival prediction model (\cref{sec:supp_survival}), its metrics (\cref{sec:supp_survival_metrics}), and
the probe used to measure site-specific information (\cref{sec:supp_site}).
%--------------------------------

%--------------------------------
\subsection{Downstream survival prediction}
\label{sec:supp_survival}
For each encoder (TITAN, vanilla CLIP, mp-CLIP, and TRACE), slide-level embeddings are extracted with the frozen encoder and used to train a survival model with identical architecture, training protocol, and selection criterion, so that differences in performance reflect the embeddings alone.
%-----------

%-----------
\parahead{Survival Analysis.} We use a Cox proportional hazards model with a multilayer
perceptron (MLP) risk function, similar to TITAN's model evaluation \cite{ding2025multimodal}. Given a frozen image embedding
$\mathbf{z}_i \in \mathbb{R}^d$, the MLP $m_\psi$ outputs a scalar risk score
$h_i = m_\psi(\mathbf{z}_i)$ through two hidden layers
($d \rightarrow 512 \rightarrow 256 \rightarrow 1$), each followed by ReLU
activation and dropout ($p = 0.1$), where $d = 768$ for TITAN and $d = 640$
for the contrastive models. The hazard of patient $i$ is modeled as
$\lambda(t \mid \mathbf{z}_i) = \lambda_0(t)\exp(h_i)$, where $\lambda_0(t)$
is an unspecified baseline hazard. The model is trained by minimizing the
negative Cox partial log-likelihood:
%~~~~~~~~~~~~~~~~~~~~~~~~~~~~
\begin{equation}
\mathcal{L}_{\mathrm{Cox}}
= -\frac{1}{|\mathcal{E}|}\sum_{i \in \mathcal{E}}
\left( h_i - \log \sum_{j \in \mathcal{R}(t_i)} \exp(h_j) \right),
\label{eq:cox}
\end{equation}
%~~~~~~~~~~~~~~~~~~~~~~~~~~~~
where $\mathcal{E}$ is the set of patients with observed events and
$\mathcal{R}(t_i) = \{ j : t_j \geq t_i \}$ is the risk set at time $t_i$. Individual predicted survival functions, required for the calibration metrics and reliability plots, are
obtained from the Breslow estimate of the cumulative baseline hazard computed on the training cohorts.
%-----------

%-----------
\parahead{Survival Model Training.} Each survival model is trained with AdamW (learning rate $10^{-3}$ with cosine decay to $10^{-5}$, weight decay $10^{-4}$, gradient-norm clipping at $1.0$) and batch size $64$.  Training stops when the patient-level validation C-index has not improved for $20$ epochs, and the checkpoint with the best validation C-index is retained and used for testing on internal hold-out set and external cohorts.
%--------------------------------
%--------------------------------

%--------------------------------
%--------------------------------
\subsection{Evaluation metrics}
\label{sec:supp_survival_metrics}
The survival prediction model is applied to every slide, and the log-risk scores are averaged over each patient's slides to compute a patient-level score $\hat{\eta}_i$, which is then used by the evaluation metrics to assess the model performance.
%---------------

%---------------
\parahead{Concordance index.}
Following \citet{harrell1982evaluating}, a pair $(i,j)$ is comparable  if $\delta_i = 1$ and either
$t_i < t_j$, or $t_i = t_j$ and $\delta_j = 0$. The C-index is the fraction of comparable pairs in which the patient who died earlier
was assigned the higher risk,
\begin{equation}
  C = \frac{\sum_{i \neq j} \mathds{1}[t_i < t_j]\,\delta_i\,
            \bigl(\mathds{1}[\hat{\eta}_i > \hat{\eta}_j]
            + \tfrac{1}{2}\mathds{1}[\hat{\eta}_i = \hat{\eta}_j]\bigr)}
           {\sum_{i \neq j} \mathds{1}[t_i < t_j]\,\delta_i}.
  \label{eq:cindex}
\end{equation}
A value of $0.5$ corresponds to a random ordering and $1$ to a perfect one. We compute
Eq.~\ref{eq:cindex} with \texttt{scikit-survival}~\cite{polsterl2020scikitsurvival}. 
%---------------

%---------------
\parahead{Bootstrap uncertainty.} We report each metric on the full evaluation cohort, with the standard deviation over $B = 2{,}000$ patient-level bootstrap resamples; resamples in which a metric is undefined
(\eg, all patients without observed events) are discarded. For model comparisons, we use paired bootstrap differences, evaluating all models on the same resampled patients, which accounts for correlated errors. For mean and std values reported in Table~\ref{tab:cindex_sd}, patients are resampled within each cohort, per-cohort values are averaged with equal weights, and the same resamples are used for all models.
%---------------

%---------------
\parahead{Integrated Brier score.}
The Brier score at time $t$ is the mean squared difference between the predicted survival probability and the observed survival status at $t$. Censoring is handled using inverse probability of censoring weighting (IPCW)~\citep{graf1999ibs},
%------------------------
\begin{equation}
\begin{split}
  \mathrm{BS}(t) = \frac{1}{N}\sum_{i=1}^{N}\Bigl[\;
    &\frac{\hat{S}_i(t)^2\,
           \mathds{1}[t_i \le t,\ \delta_i = 1]}{\hat{G}(t_i^-)} \\
    &+ \frac{\bigl(1 - \hat{S}_i(t)\bigr)^2\,
           \mathds{1}[t_i > t]}{\hat{G}(t)}\Bigr],
\end{split}
\label{eq:brier}
\end{equation}
%------------------------
where $\hat{S}_i(t)$ denotes the model's predicted probability that
patient $i$ is event-free at time $t$, $\hat{G}(t)$ is the Kaplan--Meier estimate of the censoring survival function, and $t_i^-$ denotes the instant before $t_i$. Patients censored before $t$ contribute no term but are accounted for through the weights. $\hat{G}$ is estimated on the internal
\emph{training} split. The IBS is computed by trapezoidal integration over 20 equally spaced time points between $t_{\mathrm{lo}}$ and $t_{\mathrm{hi}}$, defined as the 10th and 90th percentiles of the evaluation cohort's observed times, with $t_{\mathrm{lo}}$ floored at the earliest training time:
%------------------------
\begin{equation}
  \mathrm{IBS} = \frac{1}{t_{\mathrm{hi}} - t_{\mathrm{lo}}}
                 \int_{t_{\mathrm{lo}}}^{t_{\mathrm{hi}}} \mathrm{BS}(t)\,dt .
  \label{eq:ibs}
\end{equation}
%------------------------
 Truncating the tails keeps the censoring weights bounded (below $5$ on every external cohort). Because it compares predicted probabilities with outcomes directly, the IBS reflects both discrimination and calibration. 
 %------------------------

%------------------------
\parahead{Distribution calibration.} A survival model is
distribution-calibrated if the predicted survival probabilities at the observed times, $\hat S(t_i \mid \mathbf{z}_i)$, are uniformly distributed on $[0,1]$~\cite{haider2020isd}. For example, $10\%$ of patients should have their event while their predicted survival probability lies in $[0.9, 1]$, another $10\%$ while it lies in $[0.8, 0.9)$, and so on. We divide $[0,1]$ into $K = 10$ equal-width bins. Each patient with an observed event contributes unit mass to the bin containing $\hat S(t_i \mid \mathbf{z}_i)$. A censored patient is only known to have
survived past $t_i$, so its unit mass is spread uniformly over
$[0, \hat S(t_i \mid \mathbf{z}_i)]$~\cite{haider2020isd}. Let $p_k$ denote the resulting fraction of the total mass in bin $k$; under perfect calibration, $p_k = 1/K$ for all $k$. We visualize and quantify the deviation from uniformity as follows.
\vspace{2mm}\\
%------------------------
\noindent\emph{(1)~Calibration plots.} The reliability curves
(\Cref{fig:calibration_internal,fig:calibration_external}) plot the cumulative mass $F_k = \sum_{m=1}^{k} p_m$ against the expected value $k/K$. A perfectly calibrated model follows the diagonal. A curve above the diagonal means that too many events occur at low predicted survival, so the model underestimates survival; a curve below the diagonal means that it overestimates survival.
\vspace{2mm}\\
%------------------------
%------------------------
\noindent\emph{(2)~D-calibration mean absolute error (MAE)} summarizes each
reliability curve by its average deviation from the diagonal:
\begin{equation}
\mathrm{MAE} = \frac{1}{K}\sum_{k=1}^{K} \bigl| F_k - k/K \bigr|.
\label{eq:dcal_mae}
\end{equation}
%------------------------
\emph{(3)~Distributional divergence for calibration (DDC)} is a more recent metric, introduced by Kamran and Wiens~\cite{kamran2021estimating} and
adopted in subsequent work~\cite{lee2024toward}, that summarizes
distribution calibration as a continuous divergence rather than a
hypothesis test. It is defined as the Kullback--Leibler divergence between the binned distribution $P = (p_1, \dots, p_K)$ and the uniform distribution $Q$:
%------------------------
\begin{equation}
\mathrm{DDC} = D_{\mathrm{KL}}(P \,\|\, Q)
= \sum_{k=1}^{K} p_k \log \frac{p_k}{1/K}.
\label{eq:ddc}
\end{equation}
%------------------------
Unlike \citet{lee2024toward}, who rescale DDC to $[0,1]$, we use the unscaled divergence with the natural logarithm, so that DDC ranges from $0$ (uniform) to $\log K \approx 2.30$ (all mass in one bin).\vspace{2mm}\\
%-----------------
All three measures are computed from the same binned distribution: the plots show where and in which direction a model is miscalibrated, MAE summarizes the deviation of the plotted curve, and DDC summarizes the deviation of the histogram $P$ from uniformity. For both metrics, lower values indicate better calibration.
%------------------------

%------------------------
\parahead{Kaplan--Meier curves and log-rank test.}
To assess risk stratification, patients in each cohort are split into high- and low-risk groups at the median of $\hat{\eta}_i$, and each group's survival is estimated with the Kaplan--Meier estimator~\cite{kaplan1958}. Groups are compared with the log-rank
test~\cite{mantel1966}. We use \texttt{lifelines}~\cite{Davidson-Pilon2019} to compute and plot curves.
%------------------------

%--------------------------------
%--------------------------------
\subsection{Institution-specific bias}
\label{sec:supp_site}
To measure how much institution-specific information an embedding retains, we train a linear probe to predict submitting center from frozen patient embeddings. The probe
applies $\ell_2$ normalization and standard scaling, followed by $\ell_2$-regularized multinomial logistic regression with balanced class weights. The regularization strength is selected by inner 3-fold cross-validation within each outer training fold, using a grid spanning $10^{-4}$ to $10^2$. Performance is evaluated using patient-stratified 5-fold cross-validation, ensuring that no patient appears in both training and test folds. We retain centers with at least 20 patients per scope and report balanced accuracy (\Cref{tab:center}), for which chance is $1/K$
for $K$ included centers. Lung cancer scores combine TCGA-LUAD and TCGA-LUSC, and Colorectal cohorts combines TCGA-COAD and
TCGA-READ cases. Brain and Head-and-neck denote TCGA-GBM and TCGA-HNSC cohorts. Breast is the PLCO breast cohort. Cohort sizes are given in \Cref{tab:center_app}.\\
%----------------

%----------------
\indent To assess the prognostic information associated with center identity alone, we fit penalized Cox models (\texttt{CoxPHFitter(penalizer=0.1)}) using one-hot encoded center indicators as the sole covariates, with the largest center as the reference level within each cohort. Records with non-positive follow-up durations are excluded. Concordance is evaluated via out-of-sample 5-fold cross-validation, with folds stratified by center, except in pooled Colorectal, where they are stratified jointly by subtype and event status to avoid a test fold with no TCGA-READ events. We also report likelihood-ratio test $p$-values against the null model.
%----------------

%~~~~~~~~~~~~~~~~~~~~~~~~~~~~~~~~~~~~~~~~~~
\begin{table}[h]
  \centering
  \footnotesize
  \begin{tabular}{lccc}
    \toprule
    Cancer & $K$ & Probe $N$ & Cox $N/E$ \\
    \midrule
    Lung       & 14 & 691  & 678/259  \\
    Colorectal & 8  & 473  & 455/96   \\
    Brain      & 6  & 324  & 319/290  \\
    Head and Neck       & 6  & 306  & 304/161  \\
    Breast     & 10 & 1010 & 1010/360 \\
    \bottomrule
  \end{tabular}
  \vspace{2pt}
  \caption{\textbf{Center-signal cohort sizes.}
    $K$: number of centers ($\geq 20$ patients each).
    Probe $N$: patients in the center probe.
    Cox $N/E$: patients / observed events in the center-only
    Cox model.}
  \label{tab:center_app}
\end{table}
%~~~~~~~~~~~~~~~~~~~~~~~~~~~~~~~~~~~~~~~~~~
%===========================================

%===========================================
%  Sec:ABLATIONS
%===========================================
\section{Ablation studies}\label{sec:supp_ablation}
We ablate one component of TRACE at a time, keeping the data splits,
architecture, training protocol and downstream Cox model fixed.
%----------------------------

\begin{figure*}[t]
    \centering
    \includegraphics[width=\linewidth]{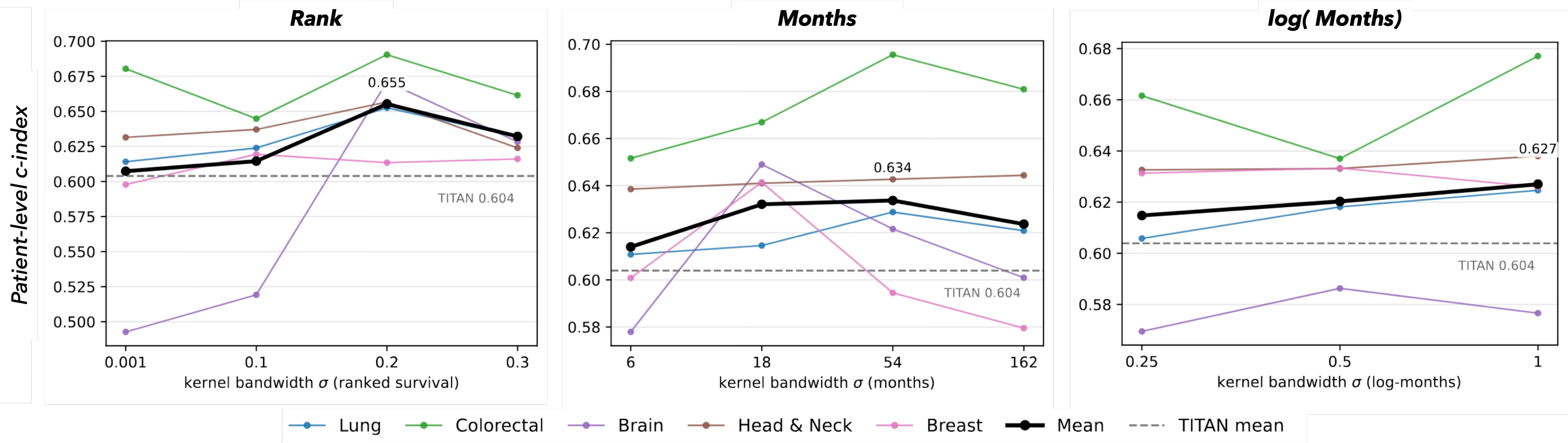}
\caption{\textbf{Kernel distance and bandwidth.} Comparison of survival
distances formulation in the kernel $W_{ij}$: normalized percentile rank (left), raw survival time in months (middle) and log survival time (right), each as a function of the bandwidth $\sigma$. Colored lines show the C-index
of TRACE per cancer type, the black line the mean performance across cancer types/cohorts. The dashed line indicates the TITAN mean performance.} 
    \label{fig:supp_sigma}
\end{figure*}

%----------------------------
\parahead{Kernel distance and bandwidth.} We study how the survival-distance parameterization affects TRACE by comparing the normalized percentile-rank distance with distances on raw survival time (months) and log survival time. For each distance, we vary the bandwidth $\sigma$ on a grid suited to its scale: $\sigma \in \{0.001, 0.1, 0.2, 0.3\}$ for ranks, $\{6, 18, 54, 162\}$ months, and $\{0.25, 0.5, 1\}$ log-months. \Cref{fig:supp_sigma} reports the C-index per cancer type. \\

%-------------------------
\indent With the rank-based distance, $\sigma = 0.2$ performs best for four of five cancer types and yields the highest mean external C-index ($0.655$, vs.\ $0.634$ for months and $0.627$ for log-months at their best bandwidths). Because ranks are expressed as fractions of the event-time distribution, $\sigma = 0.2$ corresponds to the same relative scale in every cohort: the kernel width spans one fifth of the patients with an observed event. With raw survival time, in contrast, the best bandwidth varies across cancer types, from 18 months for brain cancer to 54 months for lung and colorectal cancer. This is consistent with differences in survival distributions across diseases; for example, brain cancer, with the shortest survival, favors the smallest bandwidth. The log transform reduces but does not remove this variation. We use $\sigma = 0.2$ for all experiments. Cohorts with substantially
different outcome distributions or characteristics may still benefit from a different bandwidth.
%----------------------------
%~~~~~~~~~~~~~~~~~~~~~~~~~~~~~~~~~~~~~~~
%~~~~~~~~~~~~~~~~~~~~~~~~~~~~~~~~~~~~~~~
%----------------------------------------
%----------------------------------------

%----------------------------------------
%----------------------------------------
\parahead{Kernel family} We compare the Gaussian kernel
(\cref{eq:kernel}) with a Laplacian kernel,
$W_{ij} = \exp(-|r_i - r_j|/b)$, setting
$b = \sigma\sqrt{2\ln 2}/\ln 2$ so that both kernels have the same width at half maximum for $\sigma = 0.2$. The Gaussian kernel performs better on both the held-out sets (mean C-index $0.595$ vs.\ $0.570$) and the external cohorts ($0.655$ vs.\ $0.637$). The Gaussian kernel is flat near zero
distance and decays rapidly beyond its width, so patients with similar survival receive nearly equal weights, while patients with dissimilar survival receive little weight. The Laplacian kernel has a sharp peak at zero and heavier tails: its weights decrease already for small differences in survival but remain non-negligible for large ones. This is consistent with the bandwidth ablation, where performance decreases as dissimilar patients receive more weight.
%----------------------------------------
%----------------------------------------

%----------------------------------------
%----------------------------------------
\parahead{Projection head architecture.} The TRACE projection heads were selected with
Optuna~\cite{akiba2019optuna} optimizer. We compare them with three alternatives: (i)~a linear projection to 640 dimensions;
(ii)~the TRACE architecture with a 768-dimensional output, matching the
TITAN embedding dimension; and (iii)~a residual variant of (ii). The
residual head first projects to the output dimension and then applies one residual feed-forward block per hidden width (704, 1536, 704). Each block normalizes its input with LayerNorm, expands it to the hidden width and projects it back, $\mathbf{h} \leftarrow \mathbf{h} + W_2\,\mathrm{ReLU}(W_1\,\mathrm{LN}(\mathbf{h}))$, and a final LayerNorm is applied after the last block; $W_2$ is zero-initialized so that each block starts as the identity.
\\
The TRACE head performs best on both the held-out sets and the external
cohorts (\Cref{tab:supp_heads}). The linear projection does not improve
over TITAN, indicating that a single linear map lacks the capacity to
reorganize the embedding space. With a 768-dimensional output, the external C-index drops from $0.655$ to $0.610$, so reducing the output dimension contributes to the gain. The residual head stays close to TITAN
($0.578$ held-out, $0.604$ external), consistent with its identity
initialization keeping the embeddings near the TITAN embeddings. 
%----------------------------------------

%~~~~~~~~~~~~~~~~~~~~~~~~~~~~~~~~~~~~
\begin{table}[h]
\centering
\small
\setlength{\tabcolsep}{4pt}
\begin{tabular}{@{}lccc@{}}
\toprule
Head & Out & Held-out & External \\
\midrule
TITAN  & 768 & $0.583 \pm 0.022$ & $0.604 \pm 0.014$ \\
\midrule
Linear          & 640 & $0.583 \pm 0.022$ & $0.583 \pm 0.014$ \\
TRACE-768-d   & 768 & $0.585 \pm 0.023$ & $0.610 \pm 0.014$ \\
TRACE-Residual        & 768 & $0.578 \pm 0.022$ & $0.604 \pm 0.014$ \\
\rowcolor{gray!15}
TRACE           & 640 & $\mathbf{0.595 \pm 0.022}$ & $\mathbf{0.655 \pm 0.014}$ \\
\bottomrule
\end{tabular}
\caption{\textbf{Projection-head architecture.} Mean C-index across the five held-out sets and the eight external cohorts. All non-linear heads use hidden widths of 704, 1536 and 704. TITAN denotes the frozen embeddings without a projection head. $\pm$ denotes bootstrap standard error. Best results in bold.}
\label{tab:supp_heads}
\end{table}
%~~~~~~~~~~~~~~~~~~~~~~~~~~~~~~~~~~~~
%----------------------------------------
%----------------------------------------

%----------------------------------------
%----------------------------------------
\parahead{Loss formulation.} Extending the CLIP objective from a single positive to multiple positives with graded weights admits two natural
formulations: a weighted-positive loss, which TRACE uses (\cref{eq:trace_censored}), and a soft cross-entropy loss, which treats the normalized kernel weights as a target distribution. The two differ in
whether the sum over positives is placed inside or outside the logarithm, analogous to $\mathcal{L}^{\mathrm{sup}}_{\mathrm{in}}$ and
$\mathcal{L}^{\mathrm{sup}}_{\mathrm{out}}$ in supervised contrastive
learning used in~\cite{khosla2020supervised}. Here we compare both. Let
%------------------------------
\begin{equation}
p_{ij} = \frac{A_{ij}\exp(s_{ij})}{\sum_{k=1}^{M} A_{ik}\exp(s_{ik})}
\end{equation}
%------------------------------
be the predicted probability of text $j$ for image $i$ over the
comparison-eligible set, and let $Z_i = \sum_j W_{ij}$. For an event anchor
$i \in \mathcal{B}_u$, the image-to-text terms of the two variants are
%------------------------------
\begin{align}
\ell_i^{\mathrm{WP}}  &= -\log \sum_j W_{ij}\,p_{ij}, \\
\ell_i^{\mathrm{SCE}} &= -\frac{1}{Z_i}\sum_j W_{ij}\log p_{ij}.
\end{align}
%------------------------------
The weighted-positive loss $\ell_i^{\mathrm{WP}}$ is the image-to-text term
of \cref{eq:trace_censored} and is used throughout the paper. The soft cross-entropy
loss $\ell_i^{\mathrm{SCE}}$ generalizes
$\mathcal{L}^{\mathrm{sup}}_{\mathrm{out}}$ from uniform to graded positive weights. Text-to-image terms are defined analogously, and both directions are averaged over $\mathcal{B}_u$ as in \cref{eq:trace_censored}. The two losses differ in how strictly they enforce the kernel weights. The soft cross-entropy loss is minimized only when the predicted distribution
$p_i$ matches the normalized weights $W_{ij}/Z_i$ for every positive. The weighted-positive loss only requires the total probability assigned to
patients with similar survival to be high, leaving the model free in how it distributes probability among them.

\Cref{tab:supp_loss} compares both variants. Both improve over TITAN on the
held-out sets and the external cohorts. On the held-out sets they perform
similarly ($0.595$ vs.\ $0.599$), whereas on the external cohorts the
weighted-positive loss performs substantially better ($0.655$ vs.\ $0.620$). Similar survival is
an imperfect proxy for similar histology, as survival also depends on
factors not visible in the slide, such as treatment and comorbidities.
The soft cross-entropy loss pulls each image toward all positives in
proportion to their weights, whereas the weighted-positive loss lets the
model concentrate on the positives consistent with the image, similar to
MIL-NCE for noisy video--text pairs~\cite{miech2020end}. The weighted-positive formulation was fixed before evaluation on the test cohorts; we report the soft cross-entropy variant for comparison.

%~~~~~~~~~~~~~~~~~~~~~~~~~~~~~~~~~~~~
\begin{table}[t]
\centering
\small
\begin{tabular}{@{}lccc@{}}
\toprule
 & TITAN & Soft cross-entropy & Weighted positive \\
\midrule
Held-out (5) & 0.583 & \textbf{0.599} & 0.595 \\
External (8) & 0.604 & 0.620 & \textbf{0.655} \\
\bottomrule
\end{tabular}
\caption{\textbf{Loss formulation.} Mean C-index across the five held-out
sets and the eight external cohorts for TITAN and TRACE trained with the
soft cross-entropy and weighted-positive losses. Best results in bold.}
\label{tab:supp_loss}
\end{table}
%~~~~~~~~~~~~~~~~~~~~~~~~~~~~~~~~~~~~

%===========================================

%===========================================
%  Sec:Additional results
%===========================================
\section{Additional results}\label{app:add_results}
Here we report additional results that complement the main text, including: UMAP projections of the embeddings for all five cancer types (\cref{sec:supp_qualitative}); Kaplan--Meier risk curves (\cref{supp_survival_km}) and calibration reliability curves (\cref{sec:supp_calibration}) for all cancer types and cohorts.
%----------------------------------------------------

%----------------------------------------------------
%----------------------------------------------------
\subsection{Qualitative Assessment of Embeddings}
\label{sec:supp_qualitative} 
\begin{figure*}[t]
    \centering
    \includegraphics[width=\linewidth]{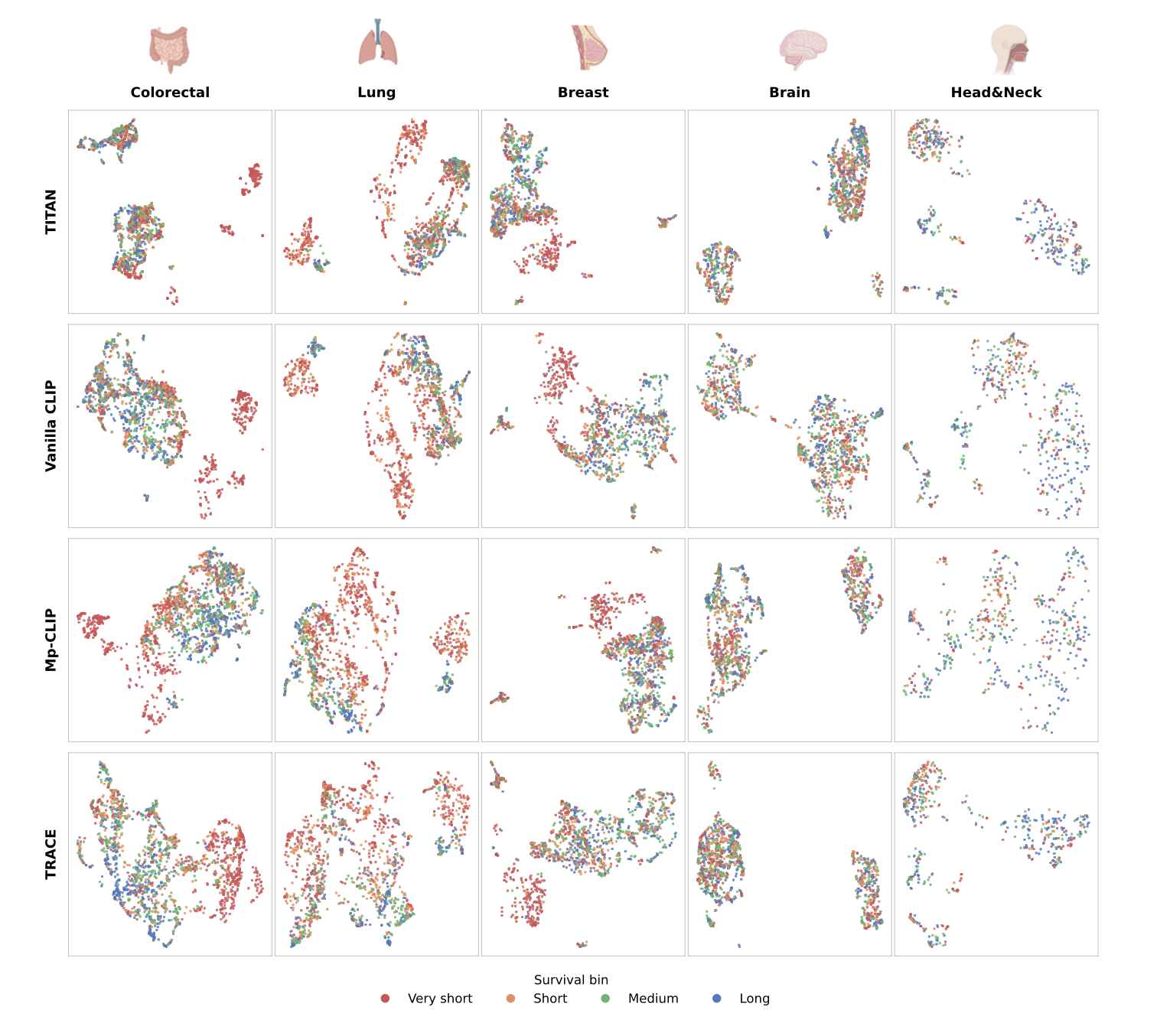}
\caption{\textbf{Embedding manifolds colored by survival group.} UMAP projections of frozen slide embeddings  for TITAN, vanilla CLIP, mp-CLIP and TRACE (rows) across five cancer types (columns). Points are colored
    by survival quartile from each cancer type's training cohort. Only patients with an observed event are shown. For lung cancer, the four external cohorts (CPTAC-LUAD, CPTAC-LUSC, US-LUAD and US-LUSC) are pooled into a single cohort for the visualization.}    
    \label{fig:umap_remaining}
\end{figure*}

\Cref{fig:umap_remaining} shows the UMAP projections of frozen slide embeddings from TITAN, vanilla CLIP, MP-CLIP and TRACE, for each cancer type colored by survival group quartiles per cancer type. Only patients with an observed event are shown, so that each patient's
survival bin reflects their true survival time. For lung cancer, the four
external cohorts (CPTAC-LUAD, CPTAC-LUSC, US-LUAD and US-LUSC) are pooled
into a single projection. While TITAN embedding show dense clusters where patients with different survival are mixed, TRACE shows a clearer prognostic organization, with a continuous gradient from short to long survival, most visibly in larger cohorts like colorectal and lung cancer. There is no visual benefit over TITAN on smaller cohorts such as brain and head and neck cancers. Notably, in colorectal and lung cancer, mp-CLIP and, to a lesser extent, vanilla CLIP also show clearer survival organization than TITAN. This suggests that aligning images with outcome descriptions alone adds prognostic structure, which TRACE further refines through similarity weighting. 
%----------------------------------------------------
%----------------------------------------------------

%----------------------------------------------------
%----------------------------------------------------
\subsection{Risk stratification} \label{supp_survival_km}
\begin{figure*}[t]
    \centering
    \includegraphics[width=.9\linewidth]{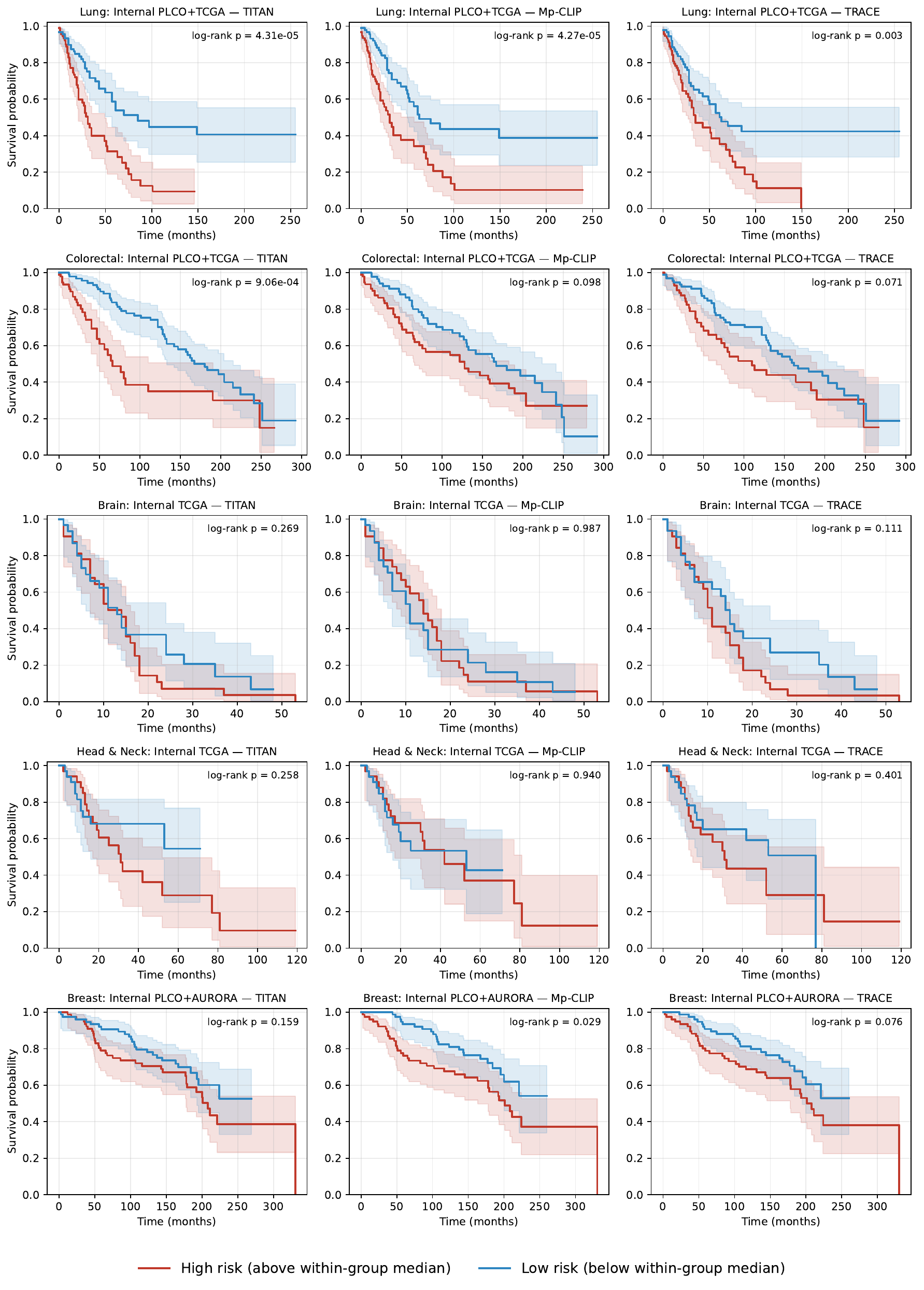}
   \caption{\textbf{Risk stratification on the held-out test sets.} Kaplan--Meier curves of overall survival for patients split at the median predicted risk within each held-out set (rows: cancer types; columns: TITAN, mp-CLIP and TRACE). Shaded regions denote 95\% confidence intervals;
  $p$-values are from two-sided log-rank tests.}
    \label{fig:KM_internal_percohort_plot}
\end{figure*}

\begin{figure*}[t]
    \centering
    \includegraphics[width=\linewidth]{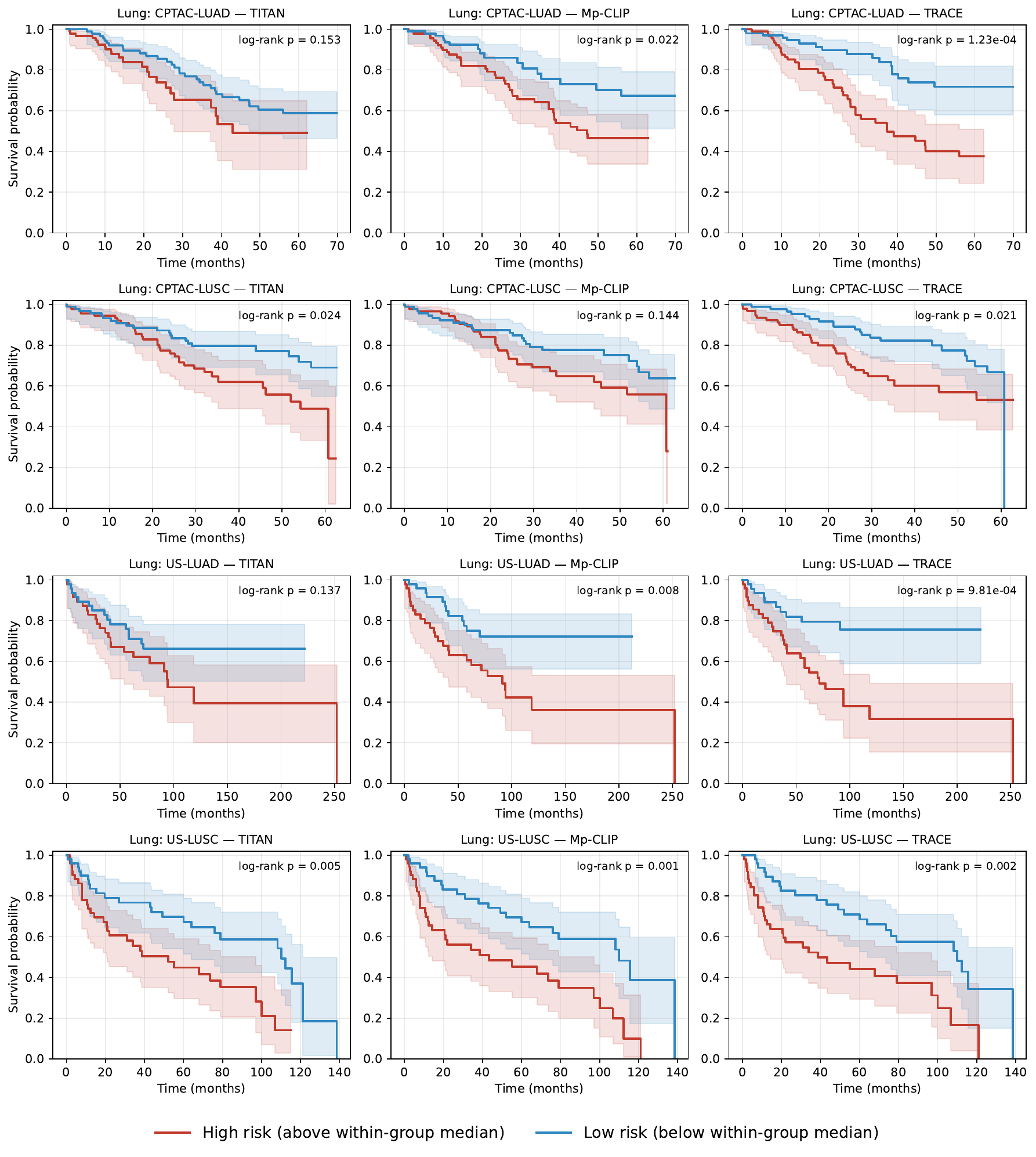}
    \caption{\textbf{Risk stratification on the external lung cancer cohorts.}
    Kaplan--Meier curves of overall survival for patients split at the median
    predicted risk within each cohort (rows: CPTAC-LUAD, CPTAC-LUSC, US-LUAD and
    US-LUSC; columns: TITAN, mp-CLIP and TRACE). Shaded regions denote 95\%
    confidence intervals; $p$-values are from two-sided log-rank tests.}
    \label{fig:km_percohort_lung}
\end{figure*}

\begin{figure*}[t]
    \centering
    \includegraphics[width=\linewidth]{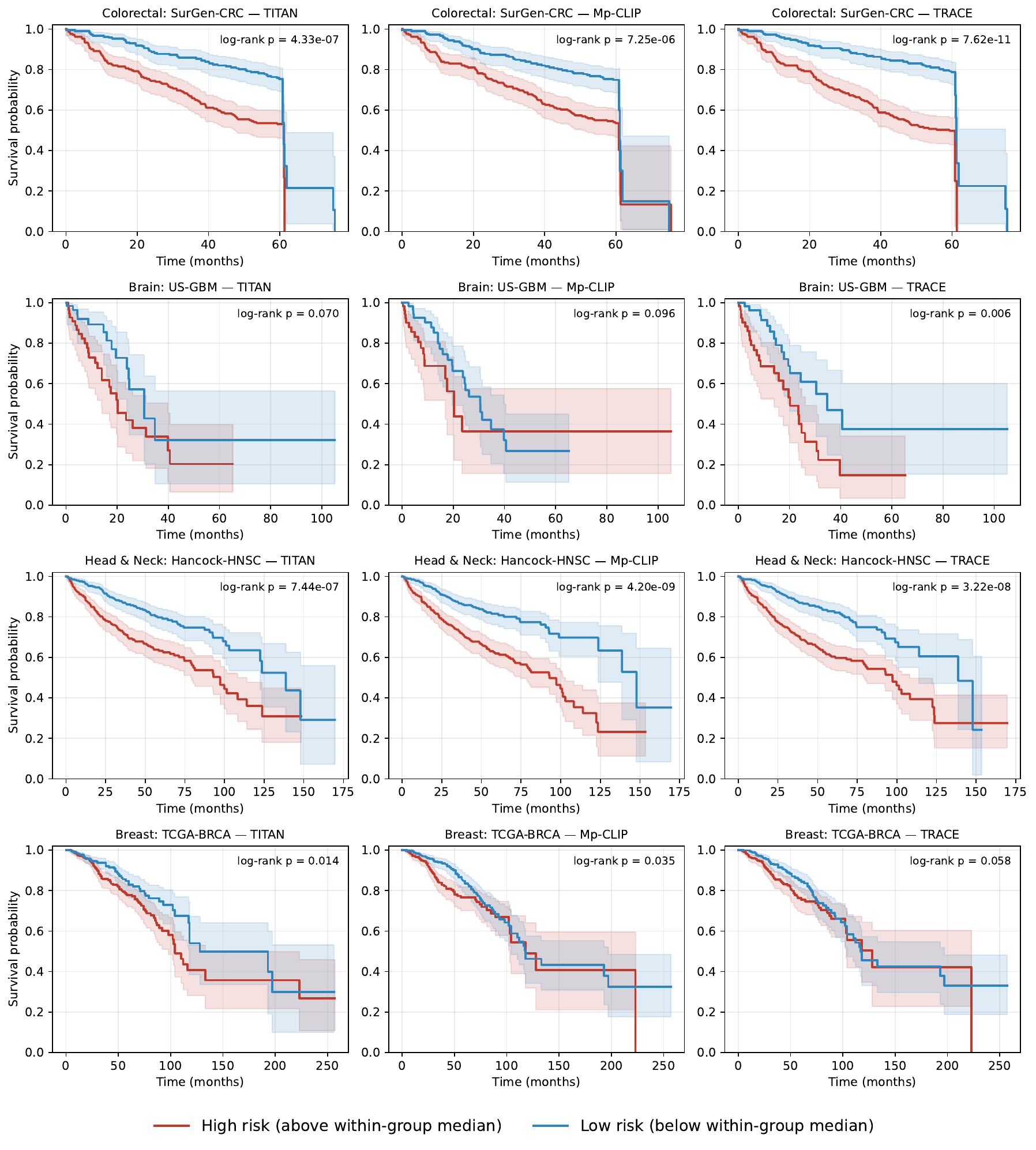}
    \caption{\textbf{Risk stratification on the remaining external cohorts.}
    Kaplan--Meier curves of overall survival for patients split at the median  predicted risk within each cohort (rows: SurGen, colorectal; US-GBM, brain; HANCOCK, head and neck; TCGA-BRCA, breast; columns: TITAN, mp-CLIP and TRACE). Shaded regions denote 95\% confidence intervals; $p$-values are from two-sided log-rank tests. The steep drop in SurGen after 60 months reflects the end of the study follow-up period.}
    \label{fig:km_percohort_other}
\end{figure*}

\Cref{fig:KM_internal_percohort_plot,fig:km_percohort_lung,fig:km_percohort_other} show Kaplan--Meier curves for high- and low-risk groups, split at the median predicted risk within each cohort, for TITAN, mp-CLIP and TRACE. We report two-sided log-rank $p$-values without correction for multiple comparisons. On the external cohorts, TRACE separates the risk groups significantly (log-rank $p < 0.05$) in 7 of 8 cohorts, compared with 6 for mp-CLIP and 5 for TITAN. The only exception is TCGA-BRCA where TITAN separates the groups ($p = 0.014$) whereas TRACE does not ($p = 0.058$).  In SurGen, the curves of all models drop sharply after 60 months, where the study follow-up ends. On the held-out sets, separation is weaker for all models and the comparison between TITAN and TRACE is consistent with the reported c-indices.  
%----------------------------------------------------

\subsection{Calibration}
\label{sec:supp_calibration}
\begin{figure*}[t]
    \centering
    \includegraphics[width=0.9\linewidth]{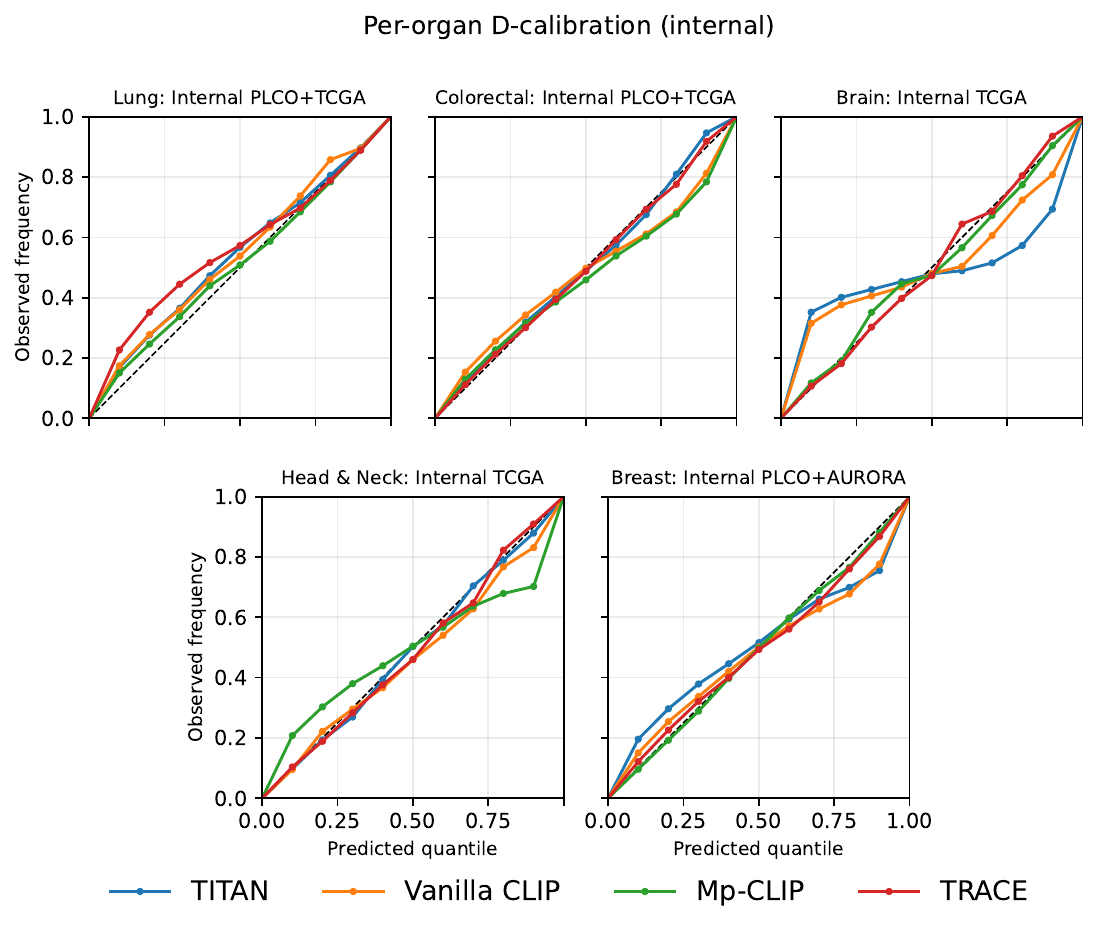}
    \caption{\textbf{Calibration on the held-out test sets.} D-calibration
reliability curves for TITAN, vanilla CLIP, mp-CLIP and TRACE on each
held-out set. The dashed diagonal line indicates perfect calibration.}
    \label{fig:calibration_internal}
\end{figure*}

\begin{figure*}[t]
    \centering
    \includegraphics[width=0.9\linewidth]{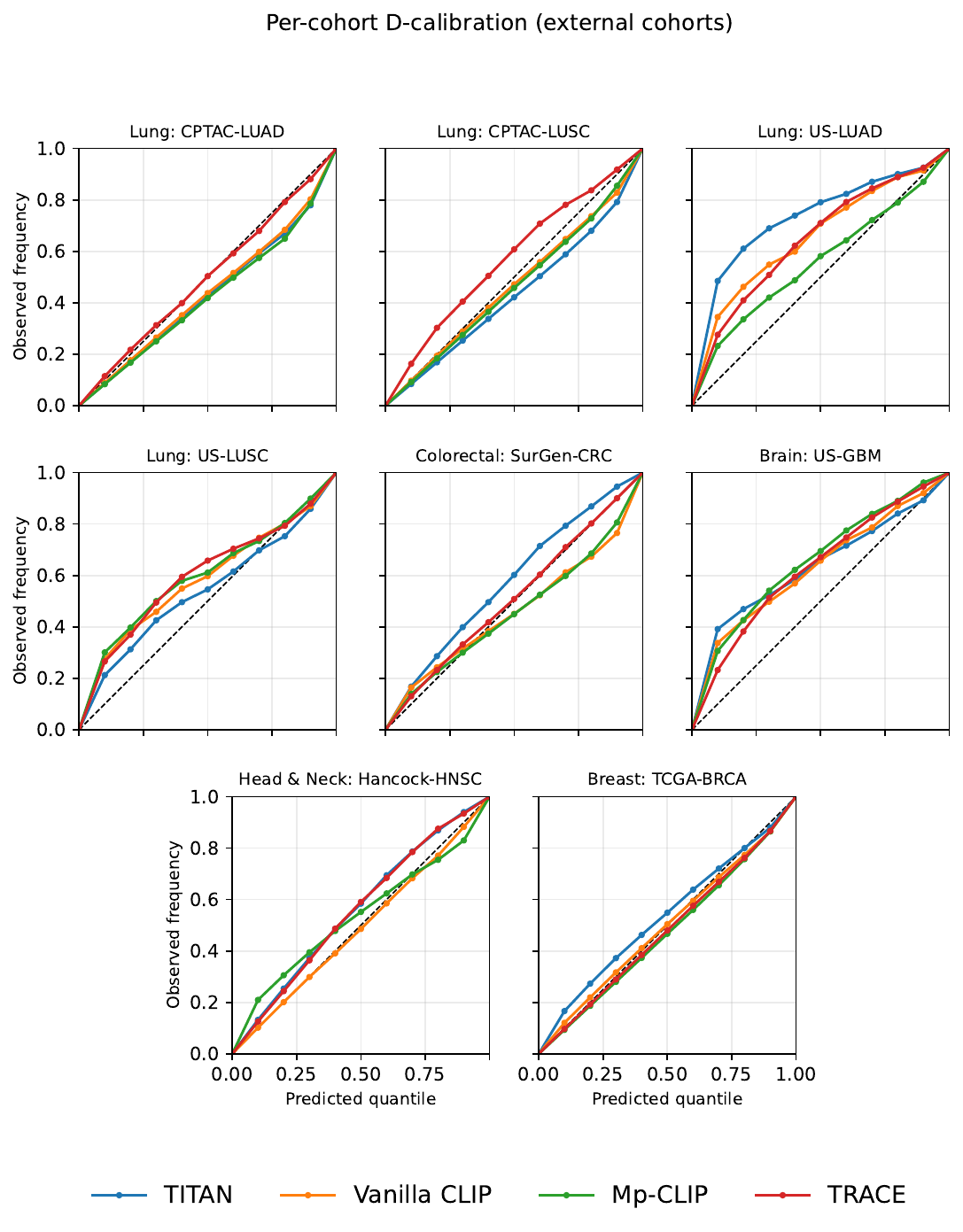}
\caption{\textbf{Calibration on the external cohorts.} D-calibration
reliability curves for TITAN, vanilla CLIP, mp-CLIP and TRACE on the eight
external cohorts. The dashed diagonal
indicates perfect calibration. Predicted survival
functions use the baseline hazard estimated on the internal training split.} 
\label{fig:calibration_external}
\end{figure*}

\Cref{fig:calibration_internal,fig:calibration_external} show D-calibration reliability curves for all four models. On the held-out sets, the largest gains are in brain and breast cancer, where TITAN and vanilla CLIP deviate strongly from the diagonal while TRACE lies close to it. On the external cohorts, the pattern is mixed: TRACE improves over TITAN in five of eight cohorts but is less well calibrated in CPTAC-LUSC and US-LUSC. This is consistent with TRACE improving substantially over TITAN in DDC ($0.146 \rightarrow 0.069$) while matching vanilla CLIP in MAE ($0.070$ vs.\ $0.069$).

%~~~~~~~~~~~~~~~~~~~~~~~~~~~~~~~~~~~~~~~
%~~~~~~~~~~~~~~~~~~~~~~~~~~~~~~~~~~~~~~~

%~~~~~~~~~~~~~~~~~~~~~~~~~~~~~~~~~~~~~~~~~~~~~~~~~~~~~~~~~~~~~~~~~~~~
%~~~~~~~~~~~~~~~~~~~~~~~~~~~~~~~~~~~~~~~~~~~~~~~~~~~~~~~~~~~~~~~~~~~~
%~~~~~~~~~~~~~~~~~~~~~~~~~~~~~~~~~~~~~~~~~~~~~~~~~~~~~~~~~~~~~~~~~~~~
%~~~~~~~~~~~~~~~~~~~~~~~~~~~~~~~~~~~~~~~~~~~~~~~~~~~~~~~~~~~~~~~~~~~~
%~~~~~~~~~~~~~~~~~~~~~~~~~~~~~~~~~~~~~~~~~~~~~~~~~~~~~~~~~~~~~~~~~~~~
%~~~~~~~~~~~~~~~~~~~~~~~~~~~~~~~~~~~~~~~~~~~~~~~~~~~~~~~~~~~~~~~~~~~~
%~~~~~~~~~~~~~~~~~~~~~~~~~~~~~~~~~~~~~~~~~~~~~~~~~~~~~~~~~~~~~~~~~~~~
%----------------------------------------------------%----------------------------------------------------

%----------------------------------------------------
%-------------------------------------------------

%~~~~~~~~~~~~~~~~~~~~~~~~~~~~~~~~~~~~~~~~~~~~~~~~~~~~~~~~~~~~~~~~~~~~
%~~~~~~~~~~~~~~~~~~~~~~~~~~~~~~~~~~~~~~~~~~~~~~~~~~~~~~~~~~~~~~~~~~~~
%~~~~~~~~~~~~~~~~~~~~~~~~~~~~~~~~~~~~~~~~~~~~~~~~~~~~~~~~~~~~~~~~~~~~

%----------------------------------------------------
%----------------------------------------------------

%===========================================

% \let\oldsubsection\subsection
% \renewcommand{\subsection}{\FloatBarrier\oldsubsection}
% \let\oldsubsubsection\subsubsection
% \renewcommand{\subsubsection}{\FloatBarrier\oldsubsubsection}

\end{document}